\documentclass[10pt,twocolumn,letterpaper]{article}

\usepackage[pagenumbers]{cvpr} 

\usepackage{tabularx}
\usepackage{pifont}
\newcommand{\cmark}{\ding{51}}
\newcommand{\xmark}{\ding{55}}

\definecolor{cvprblue}{rgb}{0.21,0.49,0.74}
\usepackage[pagebackref,breaklinks,colorlinks,allcolors=cvprblue]{hyperref}

\usepackage{booktabs}
\usepackage{multirow}
\usepackage[table]{xcolor}

\def\confName{CVPR}
\def\confYear{2027}

\title{Foveated Radar–Camera Fusion for Long-Range Object Detection}

\author{%
  \begin{tabular}{ccc}
    David G. Shatwell$^{1,2}$ & Shaojun Zhu$^2$ & Mubarak Shah$^1$ \\
  \end{tabular}\\
  {} \\
  \normalfont $^1$Institute of Artificial Intelligence, University of Central Florida \qquad $^2$ Stack AV
}

\begin{document}
\maketitle
\begin{abstract}
Detecting distant objects is essential for autonomous highway driving, yet perception degrades with range as objects shrink in the image and radar returns become sparse. Image foveation can be used to magnify distant regions and preserve small details, while radar supplies complementary geometric and motion cues; however, combining these two techniques requires associating sparse radar returns with non-uniformly warped image features. We propose Foveated Radar–Camera Fusion (FoRC), a framework for long- and ultra-long-range 2D object detection operating in perspective image space. FoRC first applies saliency-based warping to magnify distant objects. It then enriches radar returns with multi-scale visual context and renders them into a dense radar feature pyramid via feedforward Gaussian splatting. 
The Gaussian covariances are adapted using the local Jacobian of the foveation warp, keeping them aligned with the foveated image space, and deformable cross-attention then allows image features to collect relevant radar evidence around the projected neighborhood.
On the TruckDrive dataset, FoRC achieves 52.68\% overall mAP and 28.38\% ultra-long-range mAP, outperforming existing baselines by 7.27 and 6.01 points, respectively.
\end{abstract}    
\section{Introduction}
\label{sec:intro}

Reliable long-range perception gives autonomous vehicles more time to react to distant vehicles and obstacles. This is particularly important for trucks driving at highway speeds, where braking and maneuvering require a perception horizon extending to several hundred meters~\cite{Ghilotti_2026_CVPR}. At such ranges, distant objects occupy only a few image pixels, providing limited information for recognition and localization.

\begin{figure}[t]
  \centering
  \includegraphics[width=\columnwidth]{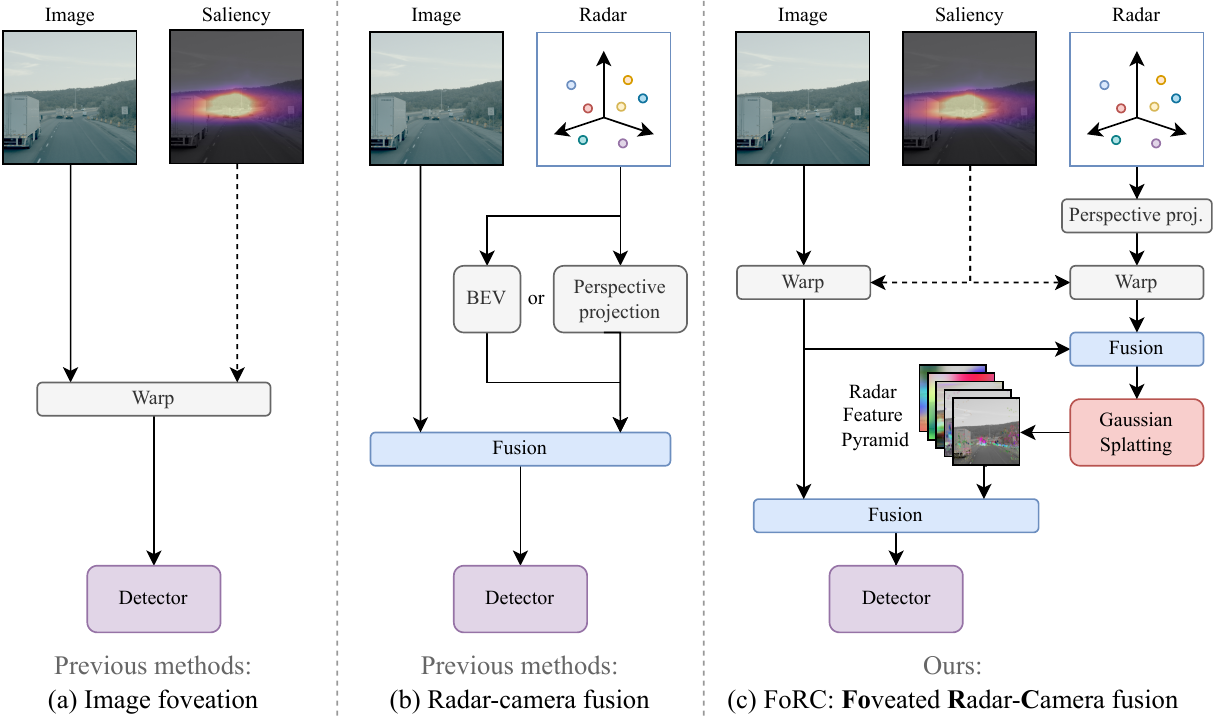}
  \caption{\textbf{Comparison of approaches to long-range 2D object detection.} (a) Image-only foveation magnifies distant objects through nonuniform image sampling. (b) Radar--camera fusion combines image features with radar represented in BEV or projected into the image plane. (c) \textbf{FoRC} combines image foveation with radar--camera fusion and feedforward Gaussian splatting to improve long- and ultra-long-range object detection.}
  \label{fig:teaser}
  \vspace{-1.0em}
\end{figure}

Most of the existing work in long-range perception targets 3D detection, where the public benchmarks cover ranges~\cite{caesar2020nuscenes,fent2024man} that extend only to 150 m. At long- (150-250 m) and ultra-long-ranges (250+ m), 3D localization is unreliable because radar returns are sparse, distant objects offer almost no visual parallax, and annotations become noisy due to sensor miscalibration, whereas 2D detection remains feasible even when depth cannot be estimated accurately. TruckDrive~\cite{Ghilotti_2026_CVPR} supports this setting with 2D annotations up to 1~km, well beyond its 3D annotations. We therefore study 2D detection in perspective image space, where objects can be magnified directly through image foveation and radar returns can be associated with image features.

In image space, the first obstacle is resolution. The image downsampling inherent to learning-based detectors reduces spatial resolution before feature extraction. Image foveation addresses this by nonuniformly resampling the image and magnifying selected regions~\cite{thavamani2021fovea,thavamani2023learning}, and recent work extends it to ultra-long-range highway detection~\cite{ewen2026telescope}. Preserving visual detail, however, addresses only part of the problem. Distant objects are still difficult to distinguish from background clutter, especially under poor lighting or weather conditions.

Radar provides complementary range and radial-velocity measurements, which can help detect distant objects even when their appearance is weak. For 2D detection, both modalities can be fused in perspective space, where radar returns are projected into the image plane and associated with image features. However, the sparsity, coarse angular resolution, and spurious reflections of radar measurements make this association difficult~\cite{chadwick2019distant}, and existing 2D radar–camera methods rely on predefined rules to rasterize radar returns~\cite{broedermann2023hrfuser,chang2020spatial,10416990}. Combining fusion with foveation also introduces a geometric challenge: calibrated radar projections refer to the original image, whereas fusion operates on nonuniformly warped features. The warp changes both a return’s projected position and the spatial extent of its neighborhood, so transforming only the location of the projected points is insufficient to align radar features distributed over nearby pixels. Fusion must therefore account for this local magnification while accommodating imperfect cross-modal correspondence.

We propose FoRC, a framework that combines image Foveation with Radar–Camera fusion for long- and ultra-long-range 2D object detection. FoRC first warps the image with saliency-based foveation and enriches each radar return with multi-scale image context. It then renders the returns into a dense feature pyramid using feedforward Gaussian splatting, adapting each Gaussian’s covariance to the local foveation Jacobian so that its shape follows the image warp. Finally, deformable cross-attention lets image features select relevant radar evidence around the projected returns. On TruckDrive, FoRC achieves 52.68\% overall mAP and 28.38\% ultra-long-range mAP, consistently outperforming baselines that rely only on image foveation or radar fusion. Our main contributions are the following:
\begin{itemize}
  \item We introduce \textbf{FoRC}, a novel fusion framework operating in perspective space that combines image foveation with radar--camera fusion for long-range object detection.
  \item We develop \textbf{foveation-aware, multi-scale radar Gaussian splatting}, which adapts the Gaussian covariances to the local foveation warp to keep rendered radar features aligned with the foveated image content.
  \item We demonstrate \textbf{improved detection performance on TruckDrive} compared to existing approaches, over all distance ranges and object classes. Our ablation studies further support the benefits of bidirectional fusion, anisotropic Gaussian support, and image foveation.
\end{itemize}
\section{Related Work}
\label{sec:related}

\noindent\textbf{Long-Range Object Detection}:
Detecting distant objects becomes increasingly difficult as their image projections shrink and range measurements from LiDAR or radar sensors become sparse. Camera-only approaches improve long-range detection with image-derived box proposals or distant 2D object supervision~\cite{jiang2024far3d,yang2024improving}, while multimodal approaches combine image visual appearance cues with LiDAR or radar measurements~\cite{zhang2021faraway,gupta2023far3det}, typically in dense BEV space. More recent methods use sparse BEV features to reduce memory requirements and extend the detection range~\cite{fan2022fully,fan2024fsd,zhang2024safdnet,li2026sparsefusion}. 

For highway perception, which places greater demand on range, LRS4Fusion~\cite{palladin2025self} combines sparse camera--LiDAR fusion with temporal aggregation for detection up to 250~m. SpotNet~\cite{foucard2024spotnet} uses image-centric, LiDAR-anchored fusion for long-range 3D detection, while  Xia et al.~\cite{xia2025robust} address sensor misalignment by jointly learning object detection and angular calibration-error estimation. Beyond these advances in 3D perception, ultra-long-range detection remains less explored. 
While TruckScenes~\cite{fent2024man} remains a popular benchmark for highway perception, its annotation range only extends to 226 m. To support evaluation at substantially greater distances, TruckDrive~\cite{Ghilotti_2026_CVPR} provides multimodal sensor data alongside 2D bounding-box annotations extending to 1 km, enabling training and evaluation where objects occupy only a few pixels.

\noindent\textbf{Camera--Radar Fusion}: Radar provides range and motion cues that complement visual information, but associating its sparse, noisy returns with image features remains challenging~\cite{nabati2021centerfusion,kim2023craft}. Many 3D detectors rely on dense radar bird's-eye-view (BEV) feature maps~\cite{kim2023crn,lin2024rcbevdet,wolters2025unleashing,chu2025racformer}, whose cost grows quadratically with range at fixed spatial resolution. Recent approaches reduce dense spatial processing through sparse BEV features and Gaussian representations~\cite{bang2026horizon3d,bai2026rags,montiel2026gaussiancar}. For 2D detection, fusion can operate directly in image space: 
Chadwick et al.~\cite{chadwick2019distant} project radar returns into image-space and fuses fuse their features concatenation,
SAF-FCOS~\cite{chang2020spatial} uses radar-derived spatial attention, HRFuser~\cite{broedermann2023hrfuser} applies local cross-attention at multiple resolutions, and CR-DINO~\cite{10416990} combines image and radar features in a Swin/DINO detector. These methods construct radar images using predefined rasterization rules, including fixed-radius circles and vertical pillars. Recent 3D detectors also perform fusion in perspective space with more sophisticated techniques, accommodating uncertain radar height through column-wise association. CRT-Fusion~\cite{kim2024crt} pools image features vertically and associates them with radar BEV features at similar azimuths, while SpaRC~\cite{wolters2026sparc} cross-attends radar features with image columns within corresponding camera frustums. 

\noindent\textbf{Image Foveation} is used to allocate more resolution to specific image regions (\textit{e.g.}, containing small or distant objects), preserving details otherwise lost through uniform downsampling. Learning to Zoom~\cite{recasens2018learning} introduced differentiable saliency-guided resampling for classification and regression, followed by related approaches for segmentation~\cite{marin2019efficient,jin2021learning}. In object detection, FOVEA~\cite{thavamani2021fovea} adapts saliency-guided resampling using separable saliency maps, allowing predicted boxes to be transformed back to the original image. LZU~\cite{thavamani2023learning} instead uses efficient, differentiable warp inversion to restore intermediate feature maps before prediction, enabling a general framework for perception. Other approaches focus on how the foveation transform is defined.
Ghosh et al.~\cite{ghosh2023learned} use a two-plane perspective prior,
while ZoomDet~\cite{wang2026adaptive} learns sampling offsets and
corresponding box transformations for UAV detection. More recently, Telescope~\cite{ewen2026telescope} introduced a new learned hyperbolic foveation mechanism controlled by a predicted center and radius, improving ultra-long-range highway detection.

Unlike existing approaches, FoRC unifies image foveation and camera--radar fusion for long- and ultra-long-range object detection. Rather than relying on predefined radar rendering heuristics, FoRC uses feedforward Gaussian splatting to render enriched radar returns into a feature pyramid. Crucially, the Gaussian centers and covariances are also warped to the foveated image-space to preserve alignment under non-uniform resampling.

\section{Method}
\label{sec:method}

\begin{figure*}[t]
  \centering
  \includegraphics[width=\textwidth]{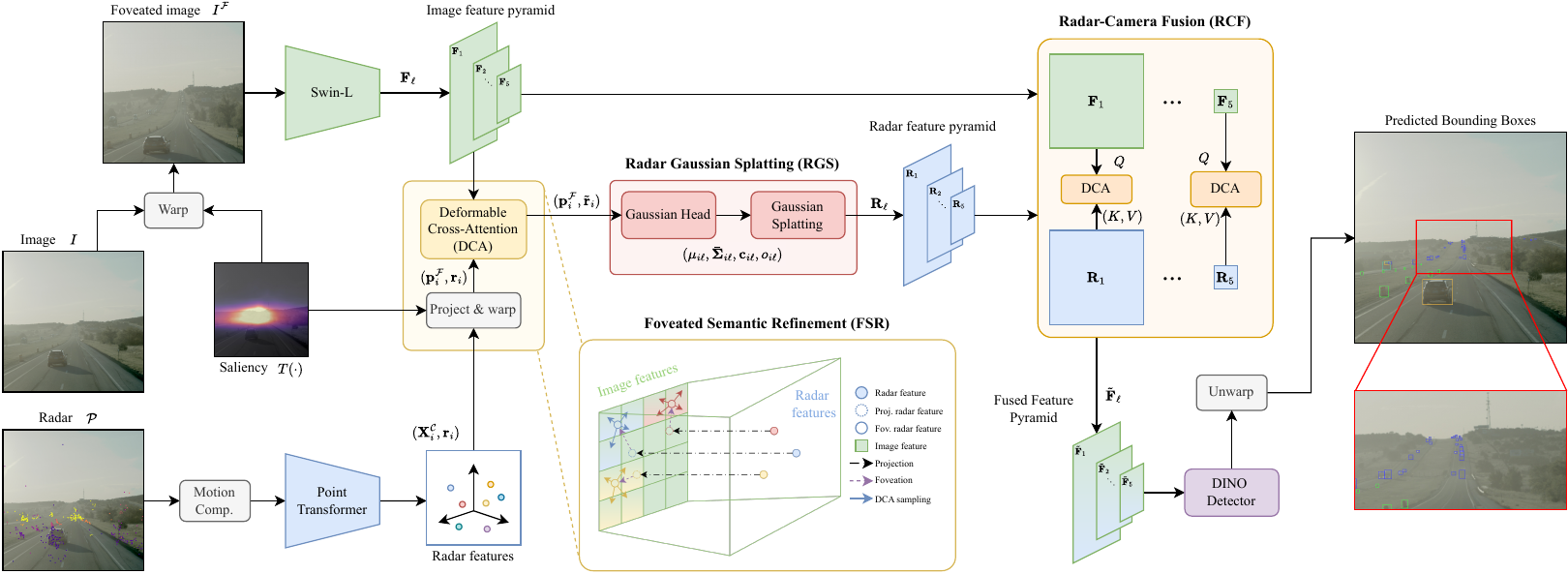}
  \caption{\textbf{Overview of FoRC.} A saliency-guided warp magnifies selected image regions before a Swin-L backbone extracts a multi-scale feature pyramid. Radar sweeps are motion-compensated and encoded by a point transformer. The radar returns are projected into the image plane and mapped through the same foveation warp. \textbf{Foveated Semantic Refinement (FSR)} uses the projected locations to gather image context through deformable cross-attention (DCA). \textbf{Radar Gaussian Splatting (RGS)} predicts a feature and Gaussian parameters for each return at every pyramid level, adapts the covariances to the local foveation geometry, and uses Gaussian splatting to render a radar feature pyramid. \textbf{Radar--Camera Fusion (RCF)} then combines the image and radar pyramids using level-wise DCA. Finally, a detection transformer processes the fused pyramid, and predicted boxes are mapped back to the original image coordinates.}
  \label{fig:main_figure}
  \vspace{-1.0em}
\end{figure*}

Figure~\ref{fig:main_figure} presents the complete FoRC pipeline, combining image foveation with radar-camera fusion. FoRC first foveates the image with a saliency-based warp (Sec.~\ref{sec:method_foveation}) and encodes it as a multi-scale feature pyramid, while the radar returns are encoded as point features (Sec.~\ref{sec:method_encoding}). In Foveated Semantic Refinement (FSR; Sec.~\ref{sec:method_semantic_refinement}), each radar return gathers visual context from the image, refining its feature vector. Radar Gaussian Splatting (RGS; Sec.~\ref{sec:method_gaussian_splatting}) then spreads these refined returns into dense radar feature maps with the same dimensions as the image pyramid, and Radar--Camera Fusion (RCF; Sec.~\ref{sec:method_radar_camera_fusion}) lets image features collect the relevant radar evidence at each scale. FSR, RGS, and RCF all operate in the foveated image frame. Finally, a detection transformer processes the fused pyramid, and predicted boxes are mapped back to the original image coordinates (Sec.~\ref{sec:method_detector}).

\subsection{Image Foveation}
\label{sec:method_foveation}
Given an image $I(\mathbf{u})$, indexed by pixel $\mathbf{u}=[u,v]^\top$, the goal of foveation is to resample $I(\mathbf{u})$ nonuniformly so that regions where small, distant objects are likely to appear are magnified. It is defined by a backward transform $T^{-1}$ that maps each pixel $\mathbf{u}^{\mathcal{F}}$ of the foveated image $I^{\mathcal{F}}$ to the source location it samples, i.e., $I^{\mathcal{F}}(\mathbf{u}^{\mathcal{F}})=I(T^{-1}(\mathbf{u}^{\mathcal{F}}))$. Following FOVEA~\cite{thavamani2021fovea}, we derive $T^{-1}$ from a saliency map $S(\mathbf{u})$, computed from the distribution of training-set bounding boxes using kernel density estimation. Marginalizing $S(\mathbf{u})$ along the image axes gives two one-dimensional maps, $S_x(u)$ and $S_y(v)$, which define the horizontal and vertical sampling curves independently.

For a horizontal warped coordinate $u^{\mathcal{F}}$, the transform $T_x^{-1}$ computes a weighted average of source coordinates:
\begin{equation}
  u = T_x^{-1}(u^{\mathcal{F}})
    = \frac{\int_0^1 u'\, S_x(u')\, k_x(u^{\mathcal{F}},u')\, du'}
           {\int_0^1 S_x(u')\, k_x(u^{\mathcal{F}},u')\, du'},
  \label{eq:fovea_inverse}
\end{equation}
where $u'$ ranges over candidate source coordinates and $k_x$ weights each one by its distance from the output location. High-saliency coordinates carry more weight, so they attract the sampling locations of nearby output pixels. Many output pixels then sample a small salient region, which appears magnified, while low-saliency regions are sampled sparsely and compressed.

The vertical transform $v=T_y^{-1}(v^{\mathcal{F}})$ is computed similarly. Because the sampling curves are monotone, we obtain the forward transform $T$ by numerically inverting each curve independently. $T$ maps radar projections and ground-truth boxes into the foveated frame, while $T^{-1}$ maps predicted boxes back to the original image coordinates.

\subsection{Image and Radar Encoding}
\label{sec:method_encoding}
\paragraph{Image encoding.}
After generating the foveated image $I^{\mathcal{F}}(\textbf{u}^\mathcal{F})$, we extract feature maps from the four stages of a Swin-L backbone and project each to 256 channels using a \(1\times1\) convolution, followed by group normalization. A fifth, coarser level is constructed from the final backbone output using a stride-2 \(3\times3\) convolution and group normalization, yielding the feature pyramid \(\{\mathbf{F}_{\ell}\}_{\ell=1}^{5}\).

\paragraph{Radar encoding.}
Let $\mathcal{P}=\{(\mathbf{X}_i^{\mathcal{R}},\mathbf{z}_i)\}_{i=1}^{N}$ denote the radar returns accumulated over up to five sweeps, where $\mathbf{X}_i^{\mathcal{R}}$ is the motion-compensated 3D location in the present-time radar coordinate frame, and $\mathbf{z}_i=[x_i,y_i,z_i,\dot{x}_i,\dot{y}_i,\dot{z}_i,\mathrm{RCS}_i,\Delta t_i]$ contains the radar attributes: position, radial velocity, radar cross section, and sweep age. Each return is expressed in the current camera coordinates as $\mathbf{X}_i^{\mathcal{C}}=\mathbf{R}_i\mathbf{X}_i^{\mathcal{R}}+\mathbf{t}_i$, where $\mathbf{R}_i$ and $\mathbf{t}_i$ are the rotation and translation between sensors. A point transformer jointly encodes the 3D coordinates and attribute vectors, producing a 72-dimensional contextual feature $\mathbf{r}_i$ for each radar return.

\subsection{Foveated Semantic Refinement (FSR)}
\label{sec:method_semantic_refinement}
FSR enriches each radar return with image context before Gaussian splatting. We implement it with deformable cross-attention (DCA)~\cite{zhu2020deformable}, where each return gathers visual evidence from a fixed number 
of locations at each level of the feature pyramid.
The radar embeddings act as queries anchored at their foveated image projections, while the multi-scale image features provide the keys and values.

We first project each return into the image plane. For a return in camera coordinates $\mathbf{X}_i^{\mathcal{C}}=[X_i,Y_i,Z_i]^\top$, the pinhole camera model gives $\mathbf{p}_i=[u_i,v_i]^\top$, with $u_i=\bar{f}_x X_i/Z_i+\bar{c}_x$ and $v_i=\bar{f}_y Y_i/Z_i+\bar{c}_y$, expressed in the normalized unfoveated image reference frame. We then apply the forward foveation transform, $\mathbf{p}_i^{\mathcal{F}}=T(\mathbf{p}_i)$, so that the projected return follows the same deformation as the image.

A projected return may not land exactly on the object that produced it because of spatial errors introduced by measurement noise and object motion across accumulated sweeps. Rather than reading the image features at a single point, we let each return predict multiple sampling offsets around its projection, allowing it to gather visual evidence from a local neighborhood and accommodate imperfect radar–image correspondence.
Before fusion, radar features are updated with learned positional encodings of their foveated locations $\mathbf{p}_i^{\mathcal{F}}$ and camera depths $d_i=Z_i$: $\hat{\mathbf{r}}_i=\mathrm{LN}(\mathbf{r}_i)+\mathbf{e}_r(\mathbf{p}_i^{\mathcal{F}},\log(1+d_i))$, where $\mathrm{LN}$ denotes layer normalization and $\mathbf{e}_r$ the positional encoding. From $\hat{\mathbf{r}}_i$, the model predicts four sampling offsets around the projection for each attention head and pyramid level. We obtain image key and value features at these locations by bilinear interpolation, and augment the keys with a learned positional embedding computed from their image locations and pyramid levels. For head $h$, attention scores compare these keys with the query $\mathbf{q}_{ih}=\mathbf{W}_{Q,h}\hat{\mathbf{r}}_i$, where $\mathbf{W}_{Q,h}$ is the query projection of head $h$:
\begin{equation}
  \alpha_{ih\ell k}
  = \mathrm{MaskedSoftmax}_{\ell,k}\!\left(
      \frac{\mathbf{q}_{ih}^{\top}\mathbf{k}_{ih\ell k}}{\sqrt{d_h}}\right),
  \label{eq:fsr_attention}
\end{equation}
with $i$ indexing returns, $\ell$ pyramid levels, $k$ the sampled locations per level, and $d _h$ the dimension of head $h$.

Attention is normalized jointly over the samples from all five levels, so a
return can combine fine appearance cues with broader object context. Each head
aggregates its sampled values as
$\mathbf{a}_{ih}=\sum_{\ell,k}\alpha_{ih\ell k}\mathbf{v}_{ih\ell k}$, and the
radar feature is updated through a learned, zero-initialized gate
$\beta$:
\begin{equation}
  \tilde{\mathbf{r}}_i
  = \mathbf{r}_i + \beta\,\mathbf{W}_O\,\mathrm{Concat}_h(\mathbf{a}_{ih}),
  \label{eq:fsr_update}
\end{equation}
where $\mathbf{W}_O$ is the output projection. Training therefore begins from
the original radar representation and gradually learns how much image
information to introduce.

\subsection{Radar Gaussian Splatting (RGS)}
\label{sec:method_gaussian_splatting}

After gathering semantic context from the image representation, RGS converts the enriched radar features $\{(\mathbf{p}_i^{\mathcal{F}},\tilde{\mathbf{r}}_i)\}_{i=1}^{N}$ into a dense radar feature pyramid. Placing each feature only at its projected cell in image space would impose a precise point-to-pixel association despite coarse radar angular resolution, multipath reflections, and temporal aggregation. We instead predict an anisotropic Gaussian~\cite{kerbl20233d} from each radar feature at every pyramid level, distributing its content over a learned neighborhood. We adapt these neighborhoods to the local foveation geometry and render them onto the corresponding image feature grids.

\paragraph{Learned radar support.}
For a radar return $i$ and pyramid level $\ell$, we use a feedforward head to predict a set of Gaussian parameters, including a new radar feature $\mathbf{c}_{i\ell}$, opacity $o_{i\ell}$, scales $\boldsymbol{\sigma}_{i\ell}$, and rotation matrix $\mathbf{R}(\theta_{i\ell})$ parameterized by orientation $\theta_{i\ell}$. The scale and rotation define the covariance
\begin{equation}
  \boldsymbol{\Sigma}_{i\ell}
  = \mathbf{R}(\theta_{i\ell})
    \operatorname{diag}(\sigma_{i\ell x}^{2},\sigma_{i\ell y}^{2})
    \mathbf{R}(\theta_{i\ell})^{\mathsf{T}},
  \label{eq:gaussian_parameters}
\end{equation}
where all parameters are predicted from $\tilde{\mathbf{r}}_i$.  We use separate heads for each pyramid level, letting the model predict Gaussian parameters with varying levels of spatial support.

\paragraph{Adapting Gaussians to foveation.}
Image foveation changes not only the location of a projected return but also the shape of its neighborhood.  A Gaussian that is appropriate in the original image can become misaligned if only its location is warped. Therefore, the covariance of the Gaussian needs to be adapted to the foveated image grid. Our solution is to use the foveation Jacobian $\mathbf{J}_i=\frac{\partial T(\mathbf{p}_i)}{\partial\mathbf{p}_i}$ to scale the Gaussian footprint according to its local warp. Let $\mathbf{S}_{\ell}$ define a transform that converts normalized image coordinates into feature cells at level $\ell$. The predicted covariance $\boldsymbol{\Sigma}_{i\ell}$ is expressed in feature-cell units before foveation. We transport it through the local Jacobian
using $\bar{\boldsymbol{\Sigma}}_{i\ell} = \mathbf{J}_{i\ell}\boldsymbol{\Sigma}_{i\ell} \mathbf{J}_{i\ell}^\top$, where $\mathbf{J}_{i\ell} = \mathbf{S}_{\ell}\mathbf{J}_{i}\mathbf{S}_{\ell}^{-1}$.
This transformation expands the radar support in magnified regions and
contracts it in compressed regions.  It also preserves anisotropy introduced
by the foveation map, keeping the rendered radar features aligned with the
warped image.

\paragraph{Gaussian rendering.}
At each pyramid level, we rasterize the radar Gaussians onto the corresponding feature level. Let $\boldsymbol{\mu}_{i\ell}=\mathbf{S}_{\ell}\mathbf{p}_{i}^{\mathcal F}$ denote the center of return $i$ at level $\ell$. Its contribution to a nearby cell $\mathbf{x}$ is
\begin{equation}
  q_{i\ell}(\mathbf{x})
  = o_{i\ell}\exp\!\left(
    -\frac{1}{2}
    (\mathbf{x}-\boldsymbol{\mu}_{i\ell})^{\mathsf T}
    \bar{\boldsymbol{\Sigma}}_{i\ell}^{-1}
    (\mathbf{x}-\boldsymbol{\mu}_{i\ell})
  \right).
  \label{eq:gaussian_contribution}
\end{equation}

Thus, returns contribute most strongly near their projected locations, while
the learned covariance controls the spatial extent and orientation of their
influence. For efficiency, we evaluate each Gaussian only within three standard
deviations of its center.

\begin{figure}[t]
  \centering
  \includegraphics[width=0.9\columnwidth]{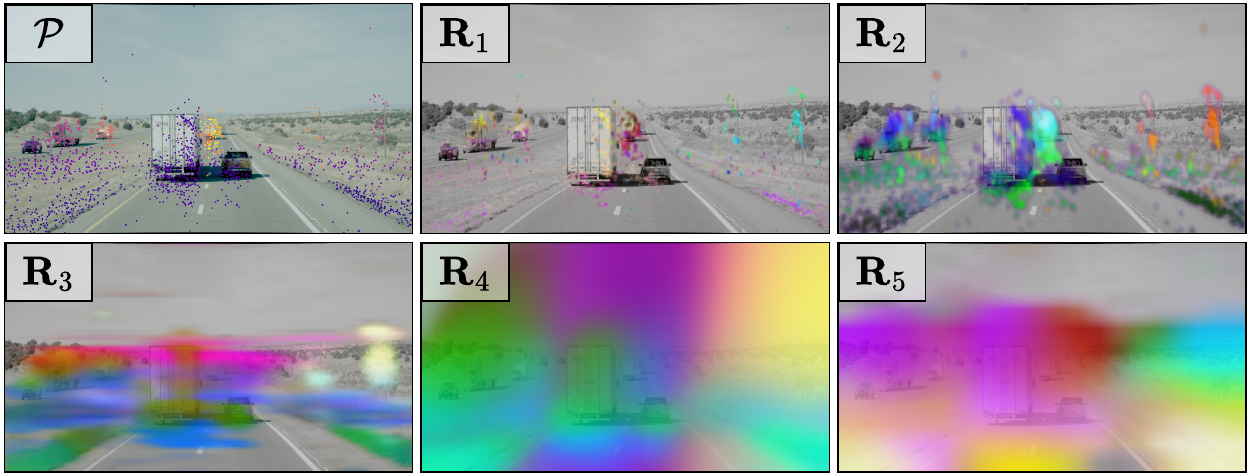}
  \caption{\textbf{Visualization of the multi-scale radar representation}. Radar returns $\mathcal{P}$ are colored by depth. The rendered radar feature maps $\{\mathbf{R}\}_{\ell=1}^5$ are visualized using per-level principal component analysis (PCA) to map their features to RGB colors.}
  \label{fig:radar_features}
  \vspace{-1.0em}
\end{figure}

Multiple radar returns may contribute to the same cell. We combine their features using a normalized weighted average and compute a separate coverage value:
\begin{equation}
  \bar{\mathbf{c}}_{\ell}(\mathbf{x})
  = \frac{\sum_i q_{i\ell}(\mathbf{x})\mathbf{c}_{i\ell}}
         {s_{\ell}(\mathbf{x})},
  \quad
  A_{\ell}(\mathbf{x}) = 1-e^{-s_{\ell}(\mathbf{x})},
  \label{eq:gaussian_aggregation}
\end{equation}
where $s_{\ell}(\mathbf{x})=\sum_i q_{i\ell}(\mathbf{x})$ is the total evidence of cell $\mathbf{x}$, and $A_{\ell}$ is the normalized evidence, which is used to distinguish cells with strong radar support from those receiving little or no evidence. Lastly, we form the radar feature map by projecting $\mathbf{R}_{\ell} = \operatorname{Proj}_{\ell}\!\left([\bar{\mathbf{c}}_{\ell},A_{\ell}]\right)$ using a linear layer. The result is a dense radar feature pyramid with the same dimensions as the image counterpart, as shown in Figure~\ref{fig:radar_features}.

\subsection{Radar--Camera Fusion (RCF)}
\label{sec:method_radar_camera_fusion}

The previous stages of the fusion network are primarily designed to increase the receptive field of the radar features via Gaussian rendering and create a dense radar representation that contains geometric information about the scene. In contrast, the main purpose of the Radar--Camera Fusion (RCF) stage is to compute a stronger fused representation that injects that geometric information back into the image feature pyramid. In practice, we implement RCF using level-wise deformable cross-attention (DCA): image features query nearby radar features and then add the mixed radar features to the image pyramid via a residual gate. This reverses the information flow of FSR, where radar returns query image features. Together, the two stages first use visual context to refine radar evidence and then use that evidence to update the image representation.

Fusion is performed independently at each pyramid level. For every image cell, the corresponding image feature predicts eight sampling locations within a bounded radius. These locations are used to sample radar features and coverage from the corresponding level $\{\mathbf{R}_{\ell}\}_{\ell=1}^{5}$ through bilinear interpolation. Mathematically, the radar--camera fusion operation is defined as
\begin{equation}
  \tilde{\mathbf{F}}_{\ell}(\mathbf{x})
  =
  \mathbf{F}_{\ell}(\mathbf{x})
  +
  \gamma_{\ell}\,
  \operatorname{DCA}_{\ell}\!\left(
    \mathbf{F}_{\ell}(\mathbf{x}),
    \mathbf{R}_{\ell},
    \mathbf{x}
  \right),
  \label{eq:radar_camera_fusion}
\end{equation}
where $\gamma_{\ell}$ is a learnable residual gate. We initialize each gate to zero, preserving the pretrained image representation at the start of training. The model then learns where radar provides useful complementary evidence at each scale.

\subsection{Detection and Training Objective}
\label{sec:method_detector}

The fused pyramid $\{\tilde{\mathbf{F}}_{\ell}\}_{\ell=1}^{5}$ is processed by a two-stage DINO detector~\cite{zhang2022dino} with a six-layer deformable encoder, a six-layer decoder, and 900 object queries.  The detector predicts classes and bounding boxes directly in the foveated frame.  During training, we apply $T$ to the ground-truth bounding boxes before Hungarian matching.  During inference, $T^{-1}$ maps each predicted box back to the unfoveated image frame.

Following DINO, the matching and detection objectives combine focal~\cite{lin2017focal} classification, $L_1$ box regression, and generalized IoU losses~\cite{rezatofighi2019generalized},
\begin{equation}
  \mathcal{L}_{\mathrm{det}}
  = \lambda_{\mathrm{cls}}\mathcal{L}_{\mathrm{focal}}
  + \lambda_{1}\mathcal{L}_{1}
  + \lambda_{\mathrm{giou}}\mathcal{L}_{\mathrm{giou}}.
  \label{eq:detection_loss}
\end{equation}

We apply the same objective to intermediate decoder outputs, encoder proposals, and denoising queries.  The image and radar encoders, both fusion stages, the Gaussian rendering heads, and the detector are optimized jointly.  

\section{Experimental Results}
\label{sec:results}

\noindent \textbf{Dataset and Evaluation Protocol}: We evaluate FoRC on the TruckDrive dataset~\cite{Ghilotti_2026_CVPR}, which contains 2,754 sequences lasting 15-25 seconds long, captured from a truck driving in various highway environments. Each sequence consists of high-resolution ($3848 \times 2168$ pixels), narrow-FoV images sampled at 5-10 Hz, 
synchronized with radar point clouds with a maximum range of 500~m.
Each sample in TruckDrive is annotated with 2D bounding boxes related to objects of interest. This includes passenger cars, semitruck cabs and trailers, motorcycles, traffic signs, pedestrians, and a generic ``vehicle'' class. To the best of our knowledge, TruckDrive is the only publicly available dataset that contains annotations up to 1 km, making it suitable for evaluating ultra-long-range object detection. 

Our evaluation follows the TruckDrive protocol~\cite{Ghilotti_2026_CVPR}. This consists of standard COCO metrics~\cite{lin2014microsoft}, including overall mAP, averaged over classes and 10 IoU thresholds (0.50 to 0.95), mAP$_{50}$ and mAP$_{75}$, as well as distance-wise mAP at short (0--50~m), medium (50--150~m), long (150--250~m), and ultra-long ($250+$~m) ranges. Because precise depth measurements are not available for the predicted or ground-truth annotations, TruckDrive estimates them from bounding box heights, the camera focal length and a shared global height prior of 1.9~m. We retain this convention for direct comparison with the tables in the TruckDrive paper. However, because the global prior can produce large distance-estimation errors for objects objects whose physical heights differ substantially from 1.9 m, we also report results using class-specific height priors in the appendix.

\noindent \textbf{Implementation Details}: We adopt the Swin-L~\cite{liu2021swin} image backbone and five-scale detection transformer from DINO~\cite{zhang2022dino}, loading all compatible pretrained weights. We use LitePT~\cite{yue2026litept} as the radar encoder, initialized with weights from its nuScenes~\cite{caesar2020nuscenes} semantic-segmentation checkpoint. The model is trained end-to-end for 12 epochs on eight NVIDIA H100 GPUs with an effective batch size of 24.
Only about 40.6\% of the training samples are synchronized with radar, whereas all validation samples are. To make use of the full training set, our training strategy retains both image-only and image--radar samples, balancing their allocation across batches. We optimize the network with AdamW~\cite{loshchilov2017decoupled} using a learning rate of $10^{-5}$ for the image backbone and $10^{-4}$ for all other components, weight decay of $10^{-4}$, and the learning rate scheduler from DINO~\cite{zhang2022dino}.

\begin{table*}[t]
  \centering
  \caption{\textbf{Object detection performance on TruckDrive (mAP, \%).} SR, MR, LR, and UR denote short-, medium-, long-, and ultra-long-range results, respectively. C and R denote camera and radar inputs. (*) indicates models trained and evaluated by us on TruckDrive.}
  \label{tab:main_results}
  \small
  \setlength{\tabcolsep}{4pt}
  \begin{tabularx}{\textwidth}{l|ccc|*{3}{>{\centering\arraybackslash}X}|*{4}{>{\centering\arraybackslash}X}}
    \toprule
    \textbf{Method} & \textbf{Sensors} & \textbf{Sampling}
      & \textbf{Backbone}
      & \textbf{mAP} & \textbf{mAP$_{50}$} & \textbf{mAP$_{75}$}
      & \textbf{mAP$_{\mathrm{SR}}$} & \textbf{mAP$_{\mathrm{MR}}$}
      & \textbf{mAP$_{\mathrm{LR}}$} & \textbf{mAP$_{\mathrm{UR}}$} \\
    \midrule
    \midrule
    DETR~\cite{carion2020end} & C & Uniform & ResNet-50
      & 12.70 & 23.90 & 12.20 & 41.20 & 24.70 & 8.90 & 1.00 \\
    ViTDet~\cite{li2022exploring} & C & Uniform & ViT-B
      & 27.30 & 37.60 & 30.80 & 58.30 & 51.80 & 33.90 & 3.30 \\
    YOLO11x~\cite{yolo11_ultralytics} & C & Uniform & CSP
      & 28.90 & 39.00 & 31.60 & 36.30 & 29.40 & 8.20 & 2.00 \\
    DINO~\cite{zhang2022dino} & C & Uniform & Swin-L
      & 37.80 & 54.20 & 40.30 & 63.90 & 54.60 & 43.20 & 15.30 \\
    \midrule
    DINO$^{*}$~\cite{zhang2022dino} & C & Uniform & Swin-L
      & 40.93 & 59.33 & 43.57 & 61.00 & 55.22 & 36.93 & 17.14 \\
    DINO$^{*}$~\cite{zhang2022dino} & C & FOVEA & Swin-L
      & 45.41 & 65.17 & 47.94 & 62.50 & 57.49 & 41.63 & 20.20 \\
    Telescope$^{*}$~\cite{ewen2026telescope} & C & Hyperbolic & SAM3
      & 39.29 & 58.99 & 42.13 & 58.60 & 50.93 & 37.48 & 16.62 \\

    Telescope$^{*}$~\cite{ewen2026telescope} & C & Hyperbolic & Swin-L
      & 45.34 & 65.62 & 48.83 & 57.79 & 54.37
      & 36.82 & 22.37 \\

    \midrule
    SAF-FCOS$^{*}$~\cite{chang2020spatial} & C+R & Uniform & ResNet-50
      & 23.82 & 36.25 & 25.90 & 33.62 & 36.59 & 22.55 & 6.21 \\
    HRFuser$^{*}$~\cite{broedermann2023hrfuser} & C+R & Uniform & HRFormer
      & 33.58 & 48.77 & 36.46 & 51.81 & 45.58 & 27.26 & 10.88 \\
    \midrule
    \rowcolor{black!6}
    \textbf{FoRC (ours)} & C+R & Uniform & Swin-L
      & \underline{52.04} & \underline{73.03} & \underline{55.46}
      & \textbf{68.63} & \textbf{61.14} & \underline{44.96}
      & \underline{27.88} \\
    \rowcolor{black!6}
    \textbf{FoRC (ours)} & C+R & FOVEA & Swin-L
      & \textbf{52.68} & \textbf{73.73} & \textbf{56.33}
      & \underline{66.67} & \textbf{61.14} & \textbf{47.49}
      & \textbf{28.38} \\
    \bottomrule
  \end{tabularx}
  \vspace{-1.0em}
\end{table*}

\subsection{Main Results}

We compare FoRC with image-only and radar--camera fusion baselines. For image-only detection, we include the baselines reported in TruckDrive~\cite{Ghilotti_2026_CVPR}. Because TruckDrive had not released its training or evaluation code at the time of our experiments, we additionally retrain DINO~\cite{zhang2022dino} on TruckDrive, both with uniform sampling and with FOVEA~\cite{thavamani2021fovea} to match FoRC's sampling. We also compare with the foveated detector Telescope~\cite{ewen2026telescope}. As no code was available for Telescope at
that time, we re-implemented it in two variants following the manuscript and guidance from the authors: one with the SAM3~\cite{carion2026sam} image encoder described in the paper, and one with a DINO-initialized Swin-L~\cite{liu2021swin} backbone that the authors recommended as a stronger baseline. Implementation details and differences from Telescope's original protocol are documented in the supplementary material. For radar--camera fusion, we train HRFuser~\cite{broedermann2023hrfuser} and SAF-FCOS~\cite{chang2020spatial} on TruckDrive using their publicly released code.

Table~\ref{tab:main_results} summarizes overall and distance-wise performance. FoRC achieves 52.68 mAP, exceeding Telescope-Swin by 7.34 points and the radar--camera baselines HRFuser and SAF-FCOS by 19.10 and 28.86 points, respectively. Substantial gains are already obtained without foveation: FoRC improves over DINO by 11.11 points overall and 10.74 points at ultra-long range. Foveation further improves long- and ultra-long-range mAP by 2.53 and 0.50 points, respectively, at the cost of 1.96 points at short range.

\begin{figure}[t]
  \centering
  \includegraphics[width=\columnwidth]{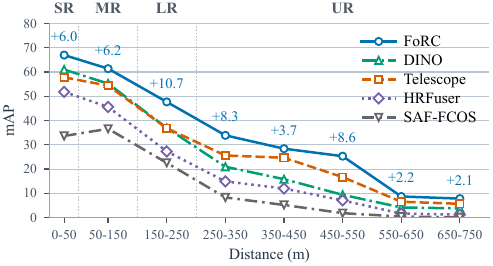}
  \caption{\textbf{Detailed ultra-long-range detection analysis on TruckDrive}. The figure expands the aggregate 250+ m results in Table~\ref{tab:main_results} into 100 m bins from 250 to 750 m.}
  \label{fig:ulr_map}
  \vspace{-0.5em}
\end{figure}

We provide further analysis of ultra-long-range performance in Figure~\ref{fig:ulr_map}, by subdividing the aggregate $250+$~m interval into 100~m bins from 250 to 750~m. While FoRC achieves the highest mAP at every range, the strongest gains occur between 0 and 550~m, which coincide with the radar's nominal 500~m range.

\begin{table*}[t]
  \centering
  \caption{\textbf{Per-class detection performance on TruckDrive (AP, \%).}
  B, PC, P, RO, SC, ST, V, and TS denote Bike, Passenger Car, Person,
  Road Obstruction, Semitruck Cab, Semitruck Trailer, Vehicle, and Traffic Sign, respectively.}
  \label{tab:class_results}
  \small
  \setlength{\tabcolsep}{4pt}
  \begin{tabularx}{\textwidth}{l|ccc|*{8}{>{\centering\arraybackslash}X}}
    \toprule
    \textbf{Method} & \textbf{Sensors} & \textbf{Sampling}
      & \textbf{Backbone}
      & \textbf{AP$_{\mathrm{B}}$} & \textbf{AP$_{\mathrm{PC}}$}
      & \textbf{AP$_{\mathrm{P}}$} & \textbf{AP$_{\mathrm{RO}}$}
      & \textbf{AP$_{\mathrm{SC}}$} & \textbf{AP$_{\mathrm{ST}}$}
      & \textbf{AP$_{\mathrm{V}}$} & \textbf{AP$_{\mathrm{TS}}$} \\
    \midrule
    \midrule
    DINO$^{*}$~\cite{zhang2022dino} & C & Uniform & Swin-L
      & 44.23 & 76.26 & 22.32 & 17.85 & 56.23 & 56.02 & 18.30 & 36.20 \\
    DINO$^{*}$~\cite{zhang2022dino} & C & FOVEA & Swin-L
      & 49.14 & 78.78 & 20.10 & 28.67 & 61.14 & 62.39 & 23.88 & 39.22 \\
    Telescope$^{*}$~\cite{ewen2026telescope} & C & Hyperbolic & Swin-L
      & 42.59 & 77.57 & 23.65 & 23.84 & 62.85 & 58.62 & 30.71 & 42.88 \\
    \midrule
    SAF-FCOS$^{*}$~\cite{chang2020spatial} & C+R & Uniform & ResNet-50
      & 0.00 & 62.65 & 2.41 & 10.14 & 47.38 & 46.08 & 6.56 & 15.32 \\
    HRFuser$^{*}$~\cite{broedermann2023hrfuser} & C+R & Uniform & HRFormer
      & 28.08 & 71.28 & 4.28 & 13.72 & 58.02 & 55.92 & 12.96 & 24.39 \\
    \midrule
    \rowcolor{black!6}
    \textbf{FoRC (ours)} & C+R & Uniform & Swin-L
      & \underline{50.27} & \underline{82.27} & \underline{26.69} & \underline{37.05}
      & \underline{73.91} & \textbf{70.85} & \underline{30.84} & \underline{44.42} \\
    \rowcolor{black!6}
    \textbf{FoRC (ours)} & C+R & FOVEA & Swin-L
      & \textbf{50.81} & \textbf{82.72} & \textbf{26.92} & \textbf{37.07}
      & \textbf{74.19} & \underline{70.25} & \textbf{32.92} & \textbf{46.58} \\
    \bottomrule
  \end{tabularx}
  \vspace{-0.5em}
\end{table*}

These gains extend across object classes, with FoRC outperforming all baselines in each of the eight categories (Table~\ref{tab:class_results}). The largest gains over Telescope-Swin occur for road obstructions and semitruck trailers, at 13.23 and 11.63 AP points, respectively. We also show that FoRC with foveation improves performance in seven object categories, particularly traffic signs and the generic ``vehicle'' class, whose instances occur predominantly at long range.

\begin{figure*}[t]
  \centering
  \includegraphics[width=\textwidth]{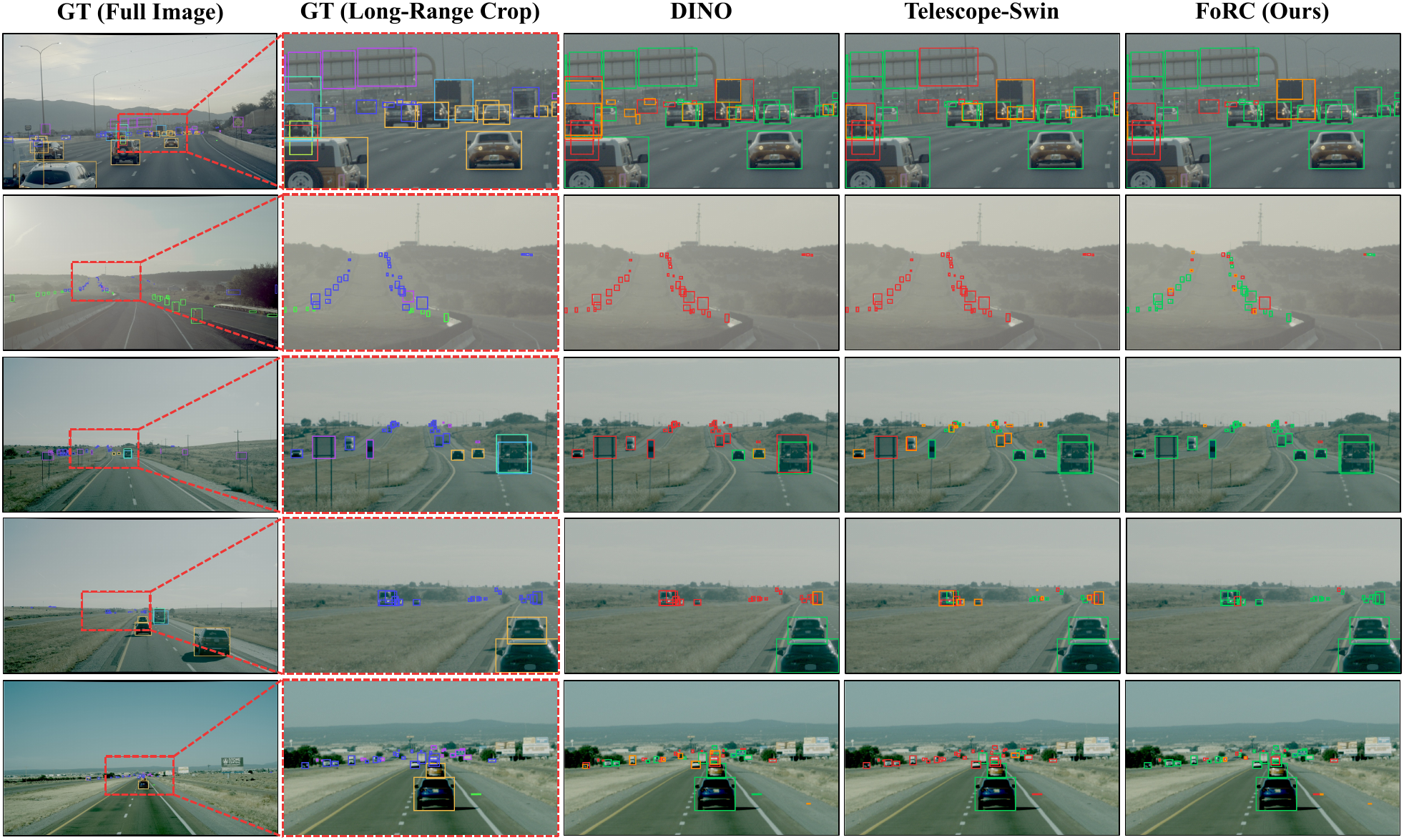}
  \caption{\textbf{Qualitative comparison on TruckDrive}~\cite{Ghilotti_2026_CVPR}. Each row shows a sample from a different validation sequence. The first column presents the full image, with a red rectangle marking the region enlarged in the remaining columns. These show the ground-truth annotations followed by detections from DINO~\cite{zhang2022dino}, Telescope-Swin~\cite{ewen2026telescope}, and our model. Ground-truth boxes in the first two columns are colored by object class. In the detection panels, green denotes true positives, red denotes missed ground-truth objects, and orange denotes false positives. Our model detects distant objects missed by the image-only baselines, especially in the ultra-long range region.}
  \label{fig:qualitative}
  \vspace{-1.0em}
\end{figure*}

\subsection{Ablation Studies}

\noindent \textbf{Fusion Mechanism.} Table~\ref{tab:fusion_ablation} isolates the contribution of the image--radar fusion design. We adapt Radar-Camera Azimuth Attention (RCA) and Sparse Frustum Fusion (SFF), originally proposed as perspective-view fusion modules within the 3D detection frameworks CRT-Fusion~\cite{kim2024crt} and SpaRC~\cite{wolters2026sparc}. We also measure the impact of FSR, our first fusion stage, on the detection metrics. Although RCA achieves higher long-range mAP, our full design performs better overall and in every other range, including gains of 4.83 and 2.03 points at short and ultra-long range. Combining FSR with RCF achieves 52.04 mAP, outperforming both adapted baselines and RCF alone.

\begin{table}[t]
  \centering
  \caption{\textbf{Comparison of image--radar fusion mechanisms (mAP, \%).} We compare our fusion design, with and without FSR, against RCA and SFF. Baselines marked with $\dagger$ are adapted from 3D object detectors to our 2D framework. All variants use uniform image sampling and the same encoders and detector.}
  \label{tab:fusion_ablation}
  \small
  \setlength{\tabcolsep}{3pt}
  \renewcommand{\arraystretch}{1.15}
  \begin{tabular}{@{}l|c|cccc@{}}
    \toprule
    \textbf{Fusion Method} & \textbf{mAP}
      & \textbf{mAP$_{\mathrm{SR}}$} & \textbf{mAP$_{\mathrm{MR}}$}
      & \textbf{mAP$_{\mathrm{LR}}$} & \textbf{mAP$_{\mathrm{UR}}$} \\
    \midrule
    \midrule
    RCA$^{\dagger}$~\cite{kim2024crt}
      & 50.24 & 63.80 & 60.16 & \textbf{45.79} & 25.85 \\
    SFF$^{\dagger}$~\cite{wolters2026sparc}
      & \underline{50.56} & 67.18 & \underline{60.41}
      & 43.96 & \underline{26.04} \\
    \midrule
    \rowcolor{black!6}
    FoRC w/o FSR
      & \underline{50.56} & \underline{68.46} & 59.72 & 43.79 & 25.19 \\
    \rowcolor{black!6}
    FoRC w/ FSR
      & \textbf{52.04} & \textbf{68.63} & \textbf{61.14}
      & \underline{44.96} & \textbf{27.88} \\
    \bottomrule
  \end{tabular}
  \vspace{-1.0em}
\end{table}

\noindent \textbf{Gaussian Splatting Design.}
Table~\ref{tab:gaussian_splatting_ablation} ablates the Gaussian design choices in FoRC's RGS stage. Without foveation (top), we vary two choices: per-level vs. shared Gaussian heads across the feature pyramid, and anisotropic vs. isotropic covariance. Using both per-level heads and anisotropic covariance results in highest perforance; replacing either one lowers ultra-long-range mAP by up to 1.9 points. With foveation enabled (bottom), we ablate transporting the Gaussian covariance through the foveation Jacobian and show that without it ultra-long-range mAP falls to 27.38, below the unfoveated design (27.88). The radar Gaussians therefore need to follow the local magnification of the warp for foveation to help at ultra-long range.

\begin{table}[t]
  \centering
  \caption{\textbf{Ablation of the radar Gaussian splatting design (mAP, \%).} Top (no foveation): comparison of shared vs. per-level Gaussian heads, as well as isotropic vs. anisotropic covariance. Bottom (foveated): effect of transporting the Gaussian covariance through the foveation Jacobian ($\mathbf{J}$).}
  \label{tab:gaussian_splatting_ablation}
  \footnotesize
  \setlength{\tabcolsep}{1.5pt}
  \renewcommand{\arraystretch}{1.15}
  \begin{tabularx}{\columnwidth}{@{}cccc|c*{4}{>{\centering\arraybackslash}X}@{}}
    \toprule
    \textbf{Fov.} & \textbf{Per-level} & \textbf{Aniso.} & $\mathbf{J}$
      & \textbf{mAP} & \textbf{mAP$_{\mathrm{SR}}$}
      & \textbf{mAP$_{\mathrm{MR}}$} & \textbf{mAP$_{\mathrm{LR}}$}
      & \textbf{mAP$_{\mathrm{UR}}$} \\
    \midrule
    \midrule
    \xmark & \cmark & \xmark & --
      & 50.88 & 67.73 & 59.86 & 44.68 & 25.94 \\
    \xmark & \xmark & \cmark & --
      &51.49 & 66.01 & 60.65
      & 44.95 & 25.99 \\
    \rowcolor{black!6}
    \xmark & \cmark & \cmark & --
      & \textbf{52.04} & \textbf{68.63} & \textbf{61.14}
      & \textbf{44.96} & \textbf{27.88} \\
    \midrule
    \cmark & \cmark & \cmark & \xmark
      & 52.29 & 66.66 & 60.81 & 46.66 & 27.38 \\
    \rowcolor{black!6}
    \cmark & \cmark & \cmark & \cmark
      & \textbf{52.68} & \textbf{66.67} & \textbf{61.14} & \textbf{47.49} & \textbf{28.38} \\
    \bottomrule
  \end{tabularx}
  \vspace{-1.0em}
\end{table}

\noindent \textbf{Foveation Mechanism.} To identify the most effective sampling strategy for image--radar fusion, we compare the warp mechanisms adapted from FOVEA~\cite{thavamani2021fovea}, LZU~\cite{thavamani2023learning}, and Telescope~\cite{ewen2026telescope} within the same framework (Table~\ref{tab:foveation_ablation}). Both FOVEA and LZU share a fixed saliency map estimated from the training set bounding boxes, with LZU additionally restoring the fused features to uniform coordinates before detection. FOVEA achieves the highest overall mAP of 52.68, exceeding hyperbolic sampling and LZU by 0.99 and 3.01 points, respectively. It also leads at medium, long, and ultra-long range, while LZU performs best at short range.

\begin{table}[t]
  \centering
  \caption{\textbf{Comparison of foveation methods for image--radar fusion (mAP, \%).} We adapt the foveation mechanisms from FOVEA, LZU, and Telescope to the same FoRC network to compare their effectiveness when combined with radar--camera fusion.}
  \label{tab:foveation_ablation}
  \small
  \setlength{\tabcolsep}{3pt}
  \renewcommand{\arraystretch}{1.15}
  \begin{tabular}{@{}l|c|cccc@{}}
    \toprule
    \textbf{Foveation} & \textbf{mAP}
      & \textbf{mAP$_{\mathrm{SR}}$} & \textbf{mAP$_{\mathrm{MR}}$}
      & \textbf{mAP$_{\mathrm{LR}}$} & \textbf{mAP$_{\mathrm{UR}}$} \\
    \midrule
    \midrule
    LZU~\cite{thavamani2023learning}
      & 49.67 & \textbf{67.55} & \underline{59.81} & 44.37 & 24.79 \\
    Hyperbolic~\cite{ewen2026telescope}
      & \underline{51.69} & 65.59 & 59.68
      & \underline{45.63} & \underline{26.30} \\
    \rowcolor{black!6}
    FOVEA~\cite{thavamani2021fovea}
      & \textbf{52.68} & \underline{66.67} & \textbf{61.14}
      & \textbf{47.49} & \textbf{28.38} \\
    \bottomrule
  \end{tabular}
  \vspace{-1.0em}
\end{table}

\section{Conclusion}
\label{sec:conclusion}

We present FoRC, a radar--camera fusion framework that combines image foveation with radar fusion in perspective image space for long- and ultra-long-range 2D object detection. FoRC enriches radar returns with image context, renders them as foveation-aware Gaussians whose covariances follow the local image warp, and lets image features gather the resulting radar evidence through deformable cross-attention. On TruckDrive, FoRC achieves 52.68\% overall mAP and raises long- and ultra-long-range mAP to 47.49\% and 28.38\%, exceeding the strongest baseline in each range by 5.86 and 6.01 points, respectively. Our ablations show that bidirectional fusion, anisotropic radar support, Jacobian covariance transport, and saliency-based foveation each improve ultra-long-range performance, with the largest gains within the radar's nominal 500\,m range.
\section*{LLM Usage Statement}

OpenAI's Codex (GPT-5.5, GPT-5.6, and GPT-6.1) assisted with polishing the
writing and with implementing, debugging, and optimizing parts of the code. The
core research ideas and manuscript content are our own. We reviewed and refined
all generated text, inspected LLM-assisted code, and tested it with edge
cases, statistical checks, reproducibility checks, and qualitative visualizations. We take full responsibility for the manuscript, implementation, and reported results.

{
    \small
    \bibliographystyle{ieeenat_fullname}
    \bibliography{main}
}

\clearpage
\maketitlesupplementary
\appendix

\section{Additional Quantitative Results}
\label{sec:supp_additional_quantitative}

\paragraph{Effect of radar at inference.}
To assess how much FoRC depends on radar, we evaluate it on the TruckDrive validation set and disable radar as an input (Tab.~\ref{tab:supp_radar_ablation}). In this setting, the model bypasses the fusion network and directly sends the image features into the detector. While removing radar lowers detection precision compared to the full model, it still remains competitive, reaching 43.95 mAP compared to 40.93 for DINO and 45.41 for DINO-FOVEA. It also outperforms both at ultra-long range (20.97 vs. 17.14 and 20.20 mAP), but falls below them at short range (54.33 vs. 61.00 and 62.50 mAP). Since radar returns are more abundant at short range, this gap may reflect FoRC relying on radar most where it is abundant.

\begin{table}[htbp]
  \centering
  \caption{\textbf{Effect of radar at inference on TruckDrive (mAP, \%).}
  C and R denote camera and radar inputs. Both FoRC variants use the same weights. $\Delta$ is the gain from enabling radar for FoRC.}
  \label{tab:supp_radar_ablation}
  \scriptsize
  \setlength{\tabcolsep}{1pt}
  \setlength{\aboverulesep}{0pt}
  \setlength{\belowrulesep}{0pt}
  \renewcommand{\arraystretch}{1.2}
  \begin{tabularx}{\columnwidth}{l|cc|*{5}{>{\centering\arraybackslash}X}}
    \toprule
    \textbf{Method} & \textbf{Sensors} & \textbf{Sampling} & \textbf{mAP}
      & \textbf{mAP$_{\mathrm{SR}}$} & \textbf{mAP$_{\mathrm{MR}}$}
      & \textbf{mAP$_{\mathrm{LR}}$} & \textbf{mAP$_{\mathrm{UR}}$} \\
    \midrule
    \midrule
    DINO~\cite{zhang2022dino} & C & Uniform
      & 40.93 & 61.00 & 55.22 & 36.93 & 17.14 \\
    DINO~\cite{zhang2022dino} & C & FOVEA
      & 45.41 & 62.50 & 57.49 & 41.63 & 20.20 \\
    \midrule
    \rowcolor{black!6}
    FoRC & C & FOVEA
      & 43.95 & 54.33 & 50.92 & 37.92 & 20.97 \\
    \rowcolor{black!6}
    FoRC & C+R & FOVEA
      & \textbf{52.68} & \textbf{66.67} & \textbf{61.14}
      & \textbf{47.49} & \textbf{28.38} \\
    \midrule
    \rowcolor{black!6}
    \multicolumn{3}{c|}{$\Delta$} & \textcolor{green!45!black}{+8.73}
      & \textcolor{green!45!black}{+12.34} & \textcolor{green!45!black}{+10.22}
      & \textcolor{green!45!black}{+9.57} & \textcolor{green!45!black}{+7.41} \\
    \bottomrule
  \end{tabularx}
  \vspace{-1em}
\end{table}

\paragraph{Inference efficiency.}
To improve inference efficiency, we propose a new model variant (FoRC-S) and compare it with the full default model (FoRC-L). FoRC-S uses a Swin-S~\cite{liu2021swin} image backbone, seven LitePT~\cite{yue2026litept} blocks, and four pyramid levels. Both variants retain the six-layer DINO encoder, six-layer decoder, and 900 object queries. More details are presented in Tab.~\ref{tab:supp_inference_comparison}.

\begin{figure}[htbp]
  \centering
  \includegraphics[width=\columnwidth]{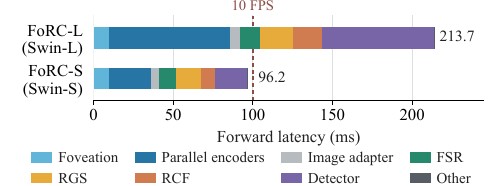}
  \caption{\textbf{FoRC forward latency by stage.}
  Each segment shows the mean latency of one stage. The encoder interval includes the time until both the image and radar branches have finished. The dashed line marks 100~ms (10~FPS).}
  \label{fig:supp_inference_latency}
  \vspace{-1em}
\end{figure}

We benchmark forward latency using one RTX A6000, BF16, batch size one, and five radar sweeps. FoRC-S reduces mean forward latency from 213.7 to 96.2~ms ($2.22\times$ speedup). Fig.~\ref{fig:supp_inference_latency} shows more details about the latency of each stage. On the TruckDrive validation set, FoRC-S reaches 44.10 mAP after eight epochs of a planned 12-epoch training schedule.

\begin{table}[htbp]
  \centering
  \caption{\textbf{FoRC model configurations and TruckDrive mAP.}}
  \label{tab:supp_inference_comparison}
  \small
  \setlength{\tabcolsep}{4pt}
  \setlength{\aboverulesep}{0.7pt}
  \setlength{\belowrulesep}{0.7pt}
  \renewcommand{\arraystretch}{0.96}
  \begin{tabularx}{\columnwidth}{@{}l|*{2}{>{\centering\arraybackslash}X}@{}}
    \toprule
    \textbf{Setting} & \textbf{FoRC-L} & \textbf{FoRC-S} \\
    \midrule
    Image backbone & Swin-L & Swin-S \\
    LitePT encoder blocks & 14 & 7 \\
    Fused pyramid levels & 5 & 4 \\
    DINO encoder / decoder layers & 6 / 6 & 6 / 6 \\
    Object queries & 900 & 900 \\
    \midrule
    TruckDrive mAP (\%) & 52.68 & 45.48 \\
    \bottomrule
  \end{tabularx}
  \vspace{-1em}
\end{table}

\paragraph{Evaluation with class-specific height priors.}
\label{sec:supp_class_height_priors}
The TruckDrive protocol~\cite{Ghilotti_2026_CVPR} estimates each object's distance from its box height using a single class-agnostic height prior of 1.9\,m. This can produce large distance errors for objects whose real height differs substantially from the prior. Telescope~\cite{ewen2026telescope} instead uses class-specific height priors, which yield more accurate distance estimates. We replicate this protocol and set the prior $H_c$ of each TruckDrive class $c$ to the median 3D cuboid height of that class. For a 2D box of height $h$ pixels, the apparent distance is $\hat{d} = f_y H_c/h$, where $f_y$ is the camera's vertical focal length in pixels, and both $f_y$ and $h$ are measured at native image resolution. Tab.~\ref{tab:supp_class_height_results} shows that under this protocol, both FoRC variants still outperform every baseline across distance ranges. Compared to TruckDrive's protocol, the largest difference is at ultra-long range (+10.94 points), highlighting the importance of using accurate distance estimates.

\begin{table*}[t]
  \centering
  \caption{\textbf{Object detection performance on TruckDrive with class-specific height priors (mAP, \%).}
  C and R denote camera and radar inputs. Best and second-best results are bold and underlined, respectively.}
  \label{tab:supp_class_height_results}
  \small
  \setlength{\tabcolsep}{4pt}
  \setlength{\aboverulesep}{0pt}
  \setlength{\belowrulesep}{0pt}
  \renewcommand{\arraystretch}{1.15}
  \begin{tabularx}{\textwidth}{l|ccc|*{3}{>{\centering\arraybackslash}X}|*{4}{>{\centering\arraybackslash}X}}
    \toprule
    \textbf{Method} & \textbf{Sensors} & \textbf{Sampling}
      & \textbf{Backbone}
      & \textbf{mAP} & \textbf{mAP$_{50}$} & \textbf{mAP$_{75}$}
      & \textbf{mAP$_{\mathrm{SR}}$} & \textbf{mAP$_{\mathrm{MR}}$}
      & \textbf{mAP$_{\mathrm{LR}}$} & \textbf{mAP$_{\mathrm{UR}}$} \\
    \midrule
    \midrule
    DINO~\cite{zhang2022dino} & C & Uniform & Swin-L
      & 40.93 & 59.33 & 43.57 & 61.93 & 51.62 & 40.38 & 26.60 \\
    DINO~\cite{zhang2022dino} & C & FOVEA & Swin-L
      & 45.41 & 65.17 & 47.94 & 63.72 & 54.89 & 46.22 & 29.66 \\
    Telescope~\cite{ewen2026telescope} & C & Hyperbolic & Swin-L
      & 45.34 & 65.62 & 48.83 & 56.17 & 53.77 & 45.67 & 28.96 \\
    \midrule
    SAF-FCOS~\cite{chang2020spatial} & C+R & Uniform & ResNet-50
      & 23.82 & 36.25 & 25.90 & 33.80 & 33.95 & 24.64 & 14.72 \\
    HRFuser~\cite{broedermann2023hrfuser} & C+R & Uniform & HRFormer  
      & 33.58 & 48.77 & 36.46 & 46.02 & 42.77 & 33.03 & 20.72 \\
    \midrule
    \rowcolor{black!6}
    \textbf{FoRC (Ours)} & C+R & Uniform & Swin-L
      & \underline{52.04} & \underline{73.03} & \underline{55.46}
      & \textbf{67.08} & \underline{58.22} & \underline{52.86}
      & \underline{38.12} \\
    \rowcolor{black!6}
    \textbf{FoRC (Ours)} & C+R & FOVEA & Swin-L
      & \textbf{52.68} & \textbf{73.73} & \textbf{56.33}
      & \underline{64.57} & \textbf{58.67} & \textbf{53.48}
      & \textbf{39.32} \\
    \bottomrule
  \end{tabularx}
\end{table*}

\begin{figure*}[t]
  \centering
  \includegraphics[width=\textwidth]{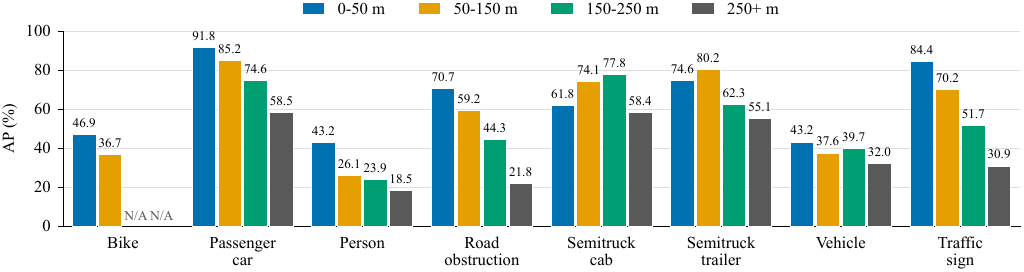}
  \caption{\textbf{Per-class, distance-wise performance of FoRC on TruckDrive (AP, \%).} 
  Distance bins use class-specific height priors. ``N/A'' indicates a class--range pair with no ground-truth examples or predictions.}
  \label{fig:supp_class_distance_ap}
  \vspace{-1em}
\end{figure*}

\paragraph{Per-class performance and error analysis.}
Fig.~\ref{fig:supp_class_distance_ap} shows AP across distance ranges for each individual object class. Our method obtains over 55\% AP for the \emph{Passenger Car}, \emph{Semitruck Cab}, and \emph{Semitruck Trailer} classes at ultra-long range. The \emph{Person} class has lower AP in that range, with 18.5\%. Two potential explanations are the small size of person boxes (median width of 20 pixels at native resolution) and low radar return counts.

\begin{figure*}[t]
  \centering
  \includegraphics[width=\textwidth]{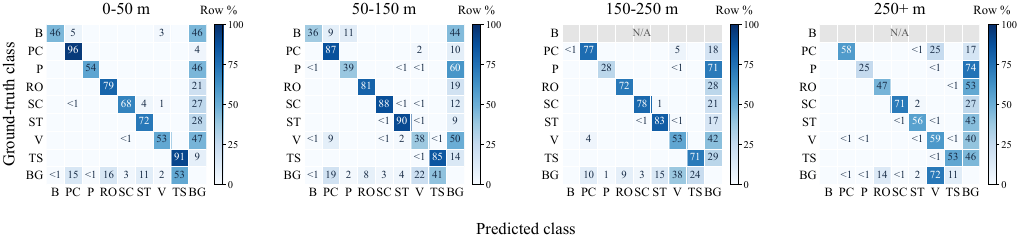}
  \caption{\textbf{Distance-wise confusion matrices of FoRC on TruckDrive.}
  Distance bins use class-specific height priors. Rows denote ground-truth classes and columns denote predicted classes. Colors and nonzero cell labels show row-normalized percentages at an IoU threshold of 0.5 and a score threshold of 0.39; $<1$ denotes a positive fraction below 1\%. N/A marks rows without observations. B, PC, P, RO, SC, ST, V, and TS denote \emph{Bike}, \emph{Passenger Car}, \emph{Person}, \emph{Road Obstruction}, \emph{Semitruck Cab}, \emph{Semitruck Trailer}, \emph{Vehicle}, and \emph{Traffic Sign}, respectively. The BG column contains missed ground truth, while the BG row contains unmatched predictions.}
  \label{fig:supp_confmat}
  \vspace{-1em}
\end{figure*}

The confusion matrices in Fig.~\ref{fig:supp_confmat} show that missed detections (false negatives) account for most ground-truth errors at every range. When objects are detected confidently, the most frequent confusion occurs between \emph{Passenger Car} and the generic \emph{Vehicle} label. Passenger cars are a subset of vehicles, and TruckDrive scores the two labels separately. At $250+$\,m, about one quarter of \emph{Passenger Car} instances are matched to predictions labeled \emph{Vehicle}.

\section{FoRC Implementation Details}

\paragraph{Image augmentations.}
During training, we apply random horizontal flip and randomly sample a vertical target dimension from $\{480,512,\ldots,800\}$ pixels, while during validation, it is fixed to 800 pixels. In both cases, we preserve the aspect ratio and cap the horizontal dimension to 1333 pixels. When using FOVEA, we apply the augmentations in native resolution ($3848 \times 2168$) and then use the saliency map to warp and resize the image directly into the target dimensions. We apply the same geometric transformations to the 2D boxes and projected radar points.

\paragraph{Radar accumulation and ego-motion compensation.} 
For every image we accumulate up to five radar sweeps. We align each sweep to the camera frame at the image timestamp using the calibrated sensor extrinsics and interpolated ego poses. Let $t_s$ and $t_0$ be the acquisition times of the radar sweep and target image, respectively, and let $T_{A\leftarrow B}$ map coordinates from frame $B$ to frame $A$. The alignment is defined as
\begin{equation}
T_{C_0\leftarrow R_s}
=
T_{C_0\leftarrow E_0}
T_{W\leftarrow E_0}^{-1}
T_{W\leftarrow E_s}
T_{E_s\leftarrow R_s},
\end{equation}
where $R_s$ is the sweep's radar frame, $C_0$ is the target camera frame, $E_s$ and $E_0$ are the corresponding ego frames, and $W$ is the world reference frame.

\paragraph{Saliency map.}
Following FOVEA~\cite{thavamani2021fovea}, we estimate a saliency map from the training-set boxes using kernel density estimation (KDE). Each box is represented by a Gaussian kernel centered on the box, with a spread that grows with the box dimensions. The kernels are evaluated on a $31 \times 54$ grid whose aspect ratio approximately matches the camera's. Let $(u_{\mathrm{px}},v_{\mathrm{px}})$ denote a grid location in reference-resolution pixels. In the same units, a box $j$ with center $(c_{u,j},c_{v,j})$, width $w_j$, and height $h_j$ yields the kernel
\begin{equation}
  \begin{aligned}
    &K_j(u_{\mathrm{px}},v_{\mathrm{px}})\\
    &\quad = \exp\!\left[-\frac{1}{2}\left(
      \frac{(u_{\mathrm{px}}-c_{u,j})^2}{64w_j}
      + \frac{(v_{\mathrm{px}}-c_{v,j})^2}{64h_j}
    \right)\right].
  \end{aligned}
\end{equation}
We normalize each box's kernel to unit mass, so that every box contributes equally. The maps generated by each bounding box are then added together, and the sum is normalized to unit mass again.

\paragraph{Warp construction.}
We evaluate Eq.~\ref{eq:fovea_inverse} numerically on a coarse grid. On the normalized image grid, summing the saliency map along each axis gives $S_x(u)=\sum_k S(u,v_k)$ and $S_y(v)=\sum_k S(u_k,v)$. At each grid point $u^{\mathcal{F}}_i$, we replace the integral in Eq.~\ref{eq:fovea_inverse} by a sum over the grid points $u_k$:
\begin{equation}
  T_x^{-1}(u^{\mathcal{F}}_i)
  = \frac{\sum_k u_k\, S_x(u_k)\, k_x(u^{\mathcal{F}}_i, u_k)}
         {\sum_k S_x(u_k)\, k_x(u^{\mathcal{F}}_i, u_k)},
\end{equation}
where $k_x(a,b)=\exp\!\big(-(a-b)^2/2\sigma^2\big)$ is a Gaussian attraction kernel with $\sigma = 1.7\,\Delta$ and $\Delta$ the grid spacing, so that each point is pulled mainly by salient regions within nearby cells. The vertical transform is computed in the same way. To handle the boundaries, we reflect the marginals and anchor each curve at the edges (0 and 1). We also blend in a small identity component, $T_x^{-1}(u^{\mathcal F}) \leftarrow (1-\epsilon)\,T_x^{-1}(u^{\mathcal F}) + \epsilon\,u^{\mathcal F}$, to keep each curve strictly increasing. Finally, we linearly interpolate between grid points to evaluate the backward transform $T^{-1}$ and invert the two curves independently to obtain the forward transform $T$.

\paragraph{Fusion ablations.}
In this section, we describe the implementation details of the fusion baselines presented in Tab.~\ref{tab:fusion_ablation}. RCA and SFF each replace FoRC's fusion pipeline and operate in perspective space, associating radar returns with image columns. We first assign each return $i$ to the feature-map column $c_{i\ell}=\lfloor W_\ell u_i\rfloor$ containing its projection, where $W_\ell$ is the feature map width at level $\ell$ and $u_i$ is the normalized horizontal image coordinate. Each column $c$ keeps up to $K$ valid returns closest to its center, forming the candidate set $\mathcal{C}_{\ell c}$. We embed each candidate by adding a learned positional embedding of $u_i$ and $\log(1+d_i)$ to its radar feature $\mathbf{r}_i$, and denote the resulting token by $\mathbf{r}_i^{\mathrm{emb}}$.

\textit{Radar--Camera Azimuth Attention (RCA).}
RCA~\cite{kim2024crt} associates each image column with cells in a BEV radar feature map that have a similar azimuth. Our adaptation uses the same individual LitePT features as FoRC. We project, resize, and sum the image pyramid levels $\{\mathbf{F}_\ell\}$ at the finest resolution to form a single map $\mathbf{F}$. For each column $c$, we retain up to 128 radar returns whose projections fall within it. Max pooling over height gives a column descriptor $\mathbf{w}_c$, and pooling over width gives a row descriptor $\mathbf{h}_y$. An MLP combines each radar token with its column descriptor, $\mathbf{m}_{ci}=\operatorname{MLP}([\mathbf{r}_i^{\mathrm{emb}}, \mathbf{w}_c])$, and a linear layer computes a scalar score for each pair feature $\mathbf{m}_{ci}$. We apply softmax to the scores within column $c$ and use the resulting weights to compute $\bar{\mathbf{w}}_c$, which is the weighted average of the pair features. The same radar summary can then have a different effect at each image height through the row features, $\mathbf{G}(c,y)=\mathbf{h}_y\odot\bar{\mathbf{w}}_c$. A $1\times1$ convolution is used to project $[\mathbf{F},\mathbf{G}]$ into a residual feature map $\boldsymbol{\Delta}$, which is then resized and projected to each pyramid level and added through a learned gate $\gamma_\ell$,
\begin{equation}
  \tilde{\mathbf{F}}_\ell
  = \mathbf{F}_\ell
  + \gamma_\ell P_\ell\bigl(\operatorname{Resize}_\ell
    (\boldsymbol{\Delta})\bigr),
\end{equation}
where $P_\ell$ is a level-specific $1\times1$ convolution.

\textit{Sparse Frustum Fusion (SFF).}
SFF lets each image patch feature attend to the radar returns that project to its own column frustum. Following SpaRC~\cite{wolters2026sparc}, we build the candidate sets $\mathcal{C}_{\ell c}$ independently at every level with $K=16$. For the cell at column $c$ and row $y$ of level $\ell$, the query $\mathbf{q}_\ell(c,y)$ combines the layer-normalized image feature with learned cell and level embeddings:
\begin{equation}
  \tilde{\mathbf{F}}_\ell(c,y)
  = \mathbf{F}_\ell(c,y) + \gamma_\ell
      \operatorname{MHA}\bigl(\mathbf{q}_\ell(c,y),
                              \mathbf{E}_{\ell c},
                              \mathbf{E}_{\ell c}\bigr),
\end{equation}
where $\mathbf{E}_{\ell c}$ stacks the layer-normalized tokens $\mathbf{r}_i^{\mathrm{emb}}$ for $i\in\mathcal{C}_{\ell c}$ and supplies the keys and values. All cells in a column share the same candidates, the eight-head attention block shares its weights across levels, and each level has its own learned gate $\gamma_\ell$. Cells in columns without candidates keep their original patch features.

\textit{FoRC without FSR.}
In this variant, FSR is bypassed, so the Gaussian heads receive the original LitePT features $\mathbf{r}_i$ at their image projections $\mathbf{p}_i$ instead of the FSR outputs $\tilde{\mathbf{r}}_i$. RGS and RCF are otherwise unchanged.

\section{Baseline Implementation Details}

\paragraph{DINO.}
Following TruckDrive~\cite{Ghilotti_2026_CVPR}, we fine-tune the DINO~\cite{zhang2022dino} variant using a Swin-L backbone and a five-level feature pyramid. The model is trained for 12 epochs, although it converges within the first 3. For a stronger baseline, we also train a foveated version of DINO using the warping mechanism from FOVEA~\cite{thavamani2021fovea}. The uniform sampling and foveated variants start from the same pretrained DINO checkpoint, with new randomly initialized classification heads for the TruckDrive classes.

\paragraph{Telescope.}
Because Telescope's code and weights were not available at the time of our experiments, we reimplemented its two-stage architecture~\cite{ewen2026telescope} following the paper and correspondence with the authors. In the first stage, a low-resolution image is used to predict the center and radius of the hyperbolic foveation transform. In the second stage, the image is warped, encoded, and passed to the DINO detector to predict bounding boxes in foveated space.

\textit{SAM3.}
The first variant uses a frozen SAM3~\cite{carion2026sam} encoder in both stages. In the first stage, we encode a downsampled $504\times504$ image, average-pool the coarsest feature map, and use a $256\!\to\!128\!\to\!4$ MLP to predict the foveation center and two radii $R_x$ and $R_y$, but only the larger radius $R=\max(R_x,R_y)$ is used. An MLP head is used to embed the four predicted parameters into a 256-dimensional vector that is added to the detector queries. In the second stage, SAM3 encodes the $1008\times1008$ foveated image into a three-level feature pyramid, which is passed to the DINO detector.

\textit{Swin-L.}
Following the authors' recommendation, the second variant uses a trainable Swin-L backbone, initialized from the same checkpoint as the DINO baseline. The foveation parameters are predicted by the same first-stage network as in the SAM3 variant. The foveated image is encoded by the backbone, producing a five-scale feature pyramid that is then passed to the detector. 
The Swin-L variant selects 900 object queries from the encoder output for the decoder, compared with 300 for SAM3.

\paragraph{Differences from Telescope's original protocol.} 
Telescope's authors confirmed in correspondence that their original experiments used an earlier, unreleased version of TruckDrive. Their evaluation protocol drops \emph{Semitruck Cab} annotations and excludes the \emph{Semitruck Cab} and \emph{Vehicle} classes from the mAP computation. During training and evaluation, they also discard ground-truth boxes with dimensions below 14 pixels at native image resolution, which can exclude clearly visible distant objects from evaluation, especially at long range. Unlike TruckDrive's protocol, Telescope's protocol estimates object distances using class-height averages, which is more precise compared to the fixed 1.9\,m value used in TruckDrive. While our main results follow the public TruckDrive protocol with its shared 1.9\,m height prior for better comparison with the official baselines, Sec.~\ref{sec:supp_class_height_priors} reports a separate evaluation using class-specific height priors on the same annotations, but without the additional filtering from Telescope.

\paragraph{SAF-FCOS.}
We adapt the released SAF-FCOS codebase~\cite{chang2020spatial} to TruckDrive, using its ResNet-50 FPN and multiscale spatial attention fusion. This method projects radar returns into the image plane, creates disks with a fixed radius, and rasterizes them in order to create radar maps, where the channels consist of depth and two relative velocity components. The backbone is initialized from ImageNet and trained for 12 epochs. When we tried to train the original network, the bounding box regression head produced degenerate boxes with zero gradient. Thus, we replaced the final ReLU activation, used to keep box distances positive, with softplus, allowing gradients to flow through negative pre-activation logits.

\paragraph{HRFuser.}
We adapt the released HRFuser Cascade R-CNN~\cite{broedermann2023hrfuser} to use RGB and radar. The network is initialized from the nuScenes~\cite{caesar2020nuscenes} checkpoint, but we update the classification head to the object classes in TruckDrive. As in SAF-FCOS, radar maps are generated by projecting 3\,m vertical pillars centered on the measured returns and creating channels from the radar cross section (RCS) and radial velocity. To improve proposal coverage for small objects, we use smaller anchors at the finer pyramid levels and lower the IoU threshold used to assign anchors from 0.3 to 0.1.

\section{Experiments on TruckScenes}
\label{sec:supp_truckscenes}

We ran experiments on TruckScenes~\cite{fent2024man} to test FoRC on a second truck-mounted camera--radar dataset with annotations predominantly at medium and long ranges. While TruckScenes provides 3D cuboid annotations, we derive 2D bounding boxes for both training and evaluation.

\begin{figure}[t]
  \centering
  \includegraphics[width=\columnwidth]{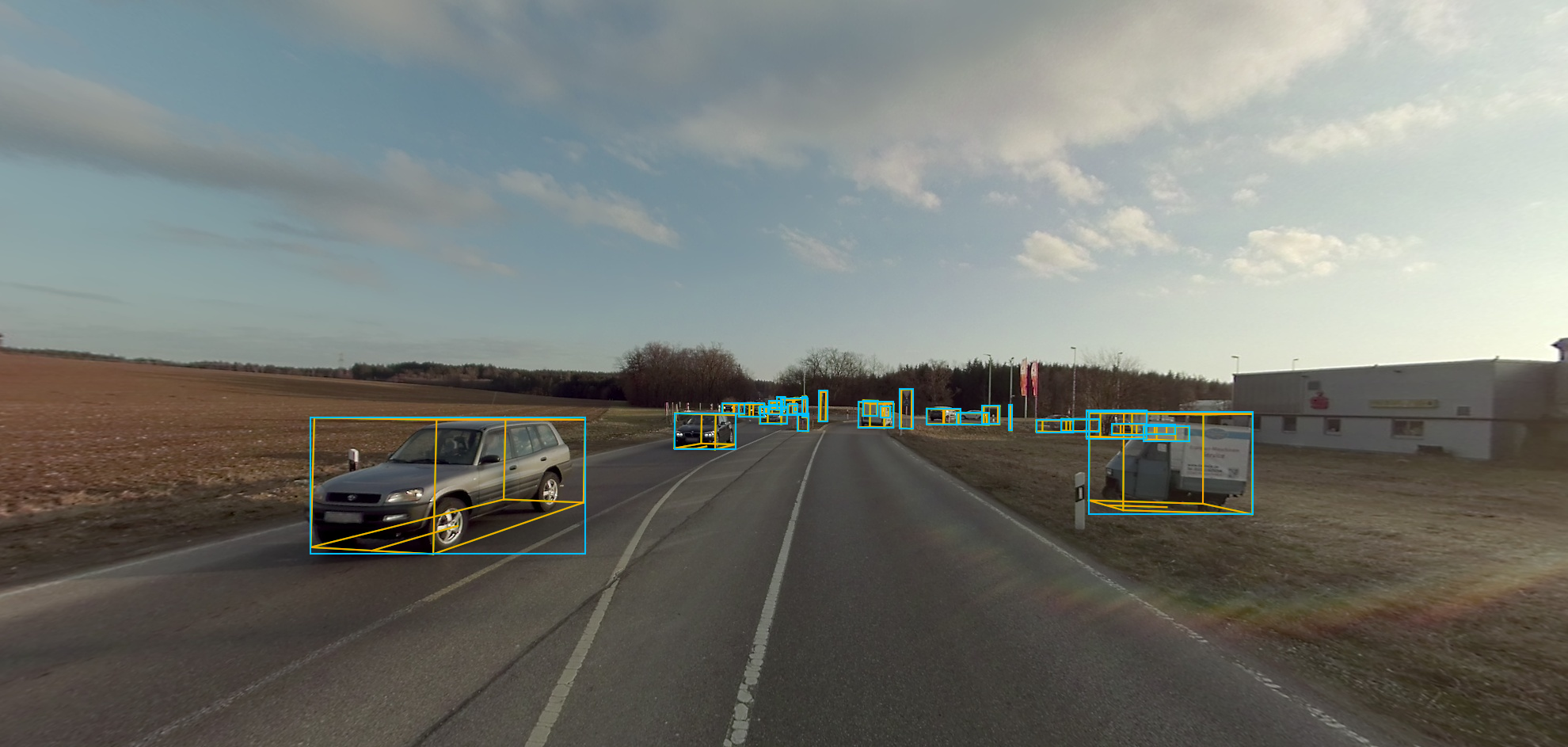}
  \caption{\textbf{Deriving 2D bounding boxes from 3D cuboids.}
  Cuboids are projected into the image and 2D bounding boxes are computed from the envelope that contains all eight projected vertices.}
  \label{fig:supp_truckscenes_projection}
  \vspace{-1em}
\end{figure}

\paragraph{Generating 2D annotations.}
We transform each cuboid into the camera frame using the ego pose and camera calibration, then project its vertices into the image plane. We create the 2D bounding boxes by finding the smallest axis-aligned rectangle enclosing the eight projected vertices (Fig.~\ref{fig:supp_truckscenes_projection}). To estimate occlusion, we rasterize the projected cuboid faces into a depth buffer and count a sample as occluded when another cuboid lies at least 0.3\,m closer along the same viewing ray. During evaluation, we remove boxes with more than 85\% occlusion, and treat them as class-specific \emph{Don't Care} regions.

\paragraph{Training setup.}
We compare DINO~\cite{zhang2022dino} against FoRC. Both models use the left-front camera. FoRC additionally accumulates up to five consecutive sweeps from each of two front-facing radars. Both models are trained for 24 epochs using AdamW~\cite{loshchilov2017decoupled} and one warmup epoch.

\paragraph{Results.}
Tab.~\ref{tab:truckscenes_results} reports overall mAP$_{50}$~\cite{lin2014microsoft} and mAP$_{50}$ over cumulative ranges of 0--25, 0--50, 0--100, and 0--150\,m following the TruckScenes evaluation protocol~\cite{fent2024man}. We report mAP$_{50}$ rather than mAP, because projected boxes in TruckScenes do not always align with the visible objects: small errors in sensor calibration or the estimated ground plane can shift a box enough that, for distant objects, an accurate prediction falls below 0.5 IoU (Sec.~\ref{sec:supp_dataset_quality}). FoRC improves overall mAP$_{50}$ from 46.95 to 50.85, and its advantage grows with range, from 2.84 points at 0--50\,m to 3.93 points at 0--150\,m. At 0--25\,m, DINO outperforms FoRC by 0.46 points, which likely reflects the short-range cost of foveation also observed on TruckDrive (Tab.~\ref{tab:main_results}).

\begin{table}[htbp]
  \centering
  \caption{\textbf{Object detection performance on TruckScenes (mAP$_{50}$, \%).}
  C and R denote camera and radar inputs. Cumulative distance ranges are in
  meters and use class-specific height priors fitted on the training set.}
  \label{tab:truckscenes_results}
  \scriptsize
  \setlength{\tabcolsep}{1pt}
  \setlength{\aboverulesep}{0pt}
  \setlength{\belowrulesep}{0pt}
  \renewcommand{\arraystretch}{1.2}
  \begin{tabularx}{\columnwidth}{l|cc|*{5}{>{\centering\arraybackslash}X}}
    \toprule
    \textbf{Method} & \textbf{Sensors} & \textbf{Sampling} & \textbf{mAP$_{50}$}
      & \textbf{0--25} & \textbf{0--50}
      & \textbf{0--100} & \textbf{0--150} \\
    \midrule
    \midrule
    DINO~\cite{zhang2022dino} & C & Uniform
      & 46.95 & \textbf{69.09} & 72.38 & 58.91 & 50.65 \\
    \rowcolor{black!6}
    \textbf{FoRC (ours)} & C+R & FOVEA
      & \textbf{50.85} & 68.64 & \textbf{75.22}
      & \textbf{62.27} & \textbf{54.58} \\

    \rowcolor{black!6}
    \midrule
    \multicolumn{3}{c|}{$\Delta$} & \textcolor{green!45!black}{+3.90}
      & \textcolor{red!70!black}{-0.45}
      & \textcolor{green!45!black}{+2.84}
      & \textcolor{green!45!black}{+3.37}
      & \textcolor{green!45!black}{+3.93} \\

    \bottomrule
  \end{tabularx}
  \vspace{-1em}
\end{table}

\begin{figure}[t]
  \centering
  \includegraphics[width=\columnwidth]{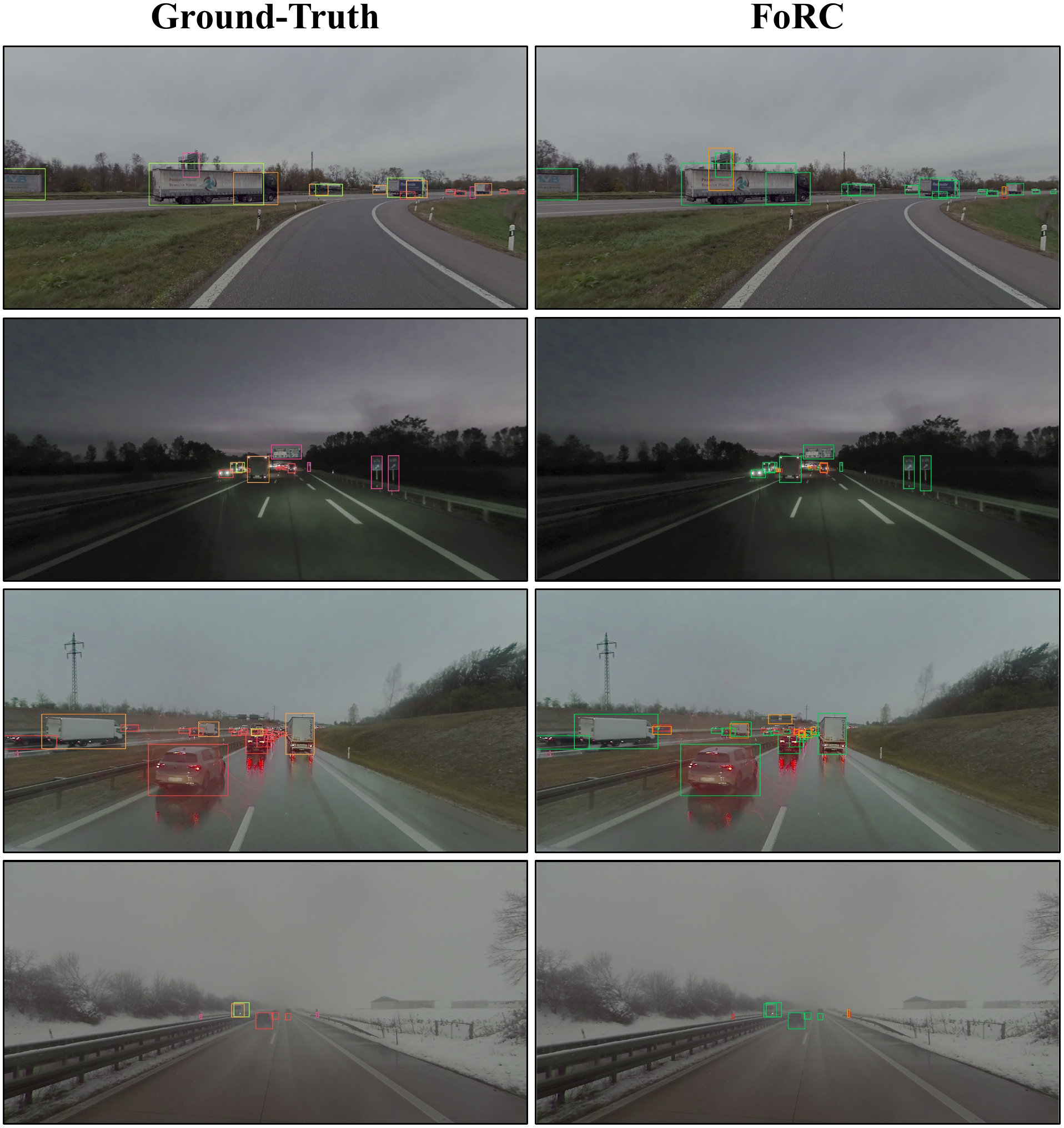}
  \caption{\textbf{Qualitative comparison on TruckScenes}~\cite{fent2024man}. FoRC performs competitively on TruckScenes, even in challenging lighting and weather conditions like night (second row), rain (third row), and snow (fourth row).}
  \label{fig:supp_qual_truckscenes}
  \vspace{-1em}
\end{figure}

\section{Unsuccessful Ideas}

We explored two additional ways to use radar in FoRC. The first generates a saliency map from the projected radar returns and combines it with the FOVEA map. The second uses a new loss to explicitly supervise the confidence of each return before Gaussian splatting. Neither variant consistently improved on its corresponding FoRC baseline. We describe both here as starting points for future work.

\paragraph{Radar-guided foveation (RGF).}
While the FOVEA prior captures the distribution of where objects tend to appear across the training set, we asked whether radar could help adapt the saliency map based on the measurements in each frame. We implemented this method using a small MLP to predict the foreground probability $q_i$ from each LitePT feature $\mathbf{r}_i$. The MLP is trained with focal loss, labeling a return as foreground if it projects inside a ground-truth 2D box.

We convert the foreground probability to a signed score $2q_i-1$ using a Gaussian $K_i$ centered around the return's projection $\mathbf{p}_i$, and render a radar evidence map $E$, which is used to reweight the FOVEA saliency map $S$,
\begin{equation}
  \begin{aligned}
    E(\mathbf{u}) &=
    \frac{\sum_i K_i(\mathbf{u})(2q_i-1)}
         {1+\sum_i K_i(\mathbf{u})},\\
    S_{\mathrm{guided}}(\mathbf{u}) &\propto
    S(\mathbf{u})\exp\!\bigl(gE(\mathbf{u})\bigr),
  \end{aligned}
\end{equation}
where $g$ is a learned scalar bounded between $[-\ln 2,\ln 2]$. Finally, we normalize $S_{\mathrm{guided}}$ to sum to one and generate the warp used to resample the image.

\paragraph{Supervised opacity modulation (SOM).}
The second idea uses a similar approach and predicts an objectness logit $z_i$ for each return. However, unlike radar-guided foveation, the logit is predicted from $\tilde{\mathbf{r}}_i$, after gathering semantic information from the image features. Predicted logits are converted into objectness scores using the sigmoid function, and supervised using label-agnostic bounding boxes with focal loss. The objectness scores are then used to adjust the Gaussian opacity of the returns. If $a_{i\ell}$ is the base opacity logit predicted for return $i$ at pyramid level $\ell$, we use
\begin{equation}
  \tilde{o}_{i\ell}
  = \sigma\!\left(a_{i\ell}+(\ln 2)\,[2\sigma(z_i)-1]\right),
\end{equation}
where $\sigma$ is the sigmoid. The correction raises opacity for objectness probabilities above $0.5$ and lowers it below $0.5$.

Tab.~\ref{tab:unsuccessful_ideas} compares each variant against FoRC. RGF nearly matches FoRC in overall mAP, improving short- and medium-range detections while decreasing them at long and ultra-long ranges. In contrast, SOM lags behind FoRC across all distance ranges. While further analysis is needed to determine why the two methods failed, we believe they are well motivated and could be improved in future work.

\begin{table}[!ht]
  \centering
  \caption{\textbf{Radar-guided foveation (RGF) and supervised opacity
  modulation (SOM) on TruckDrive (mAP, \%).} The two variants have comparable performance to FoRC, but fail to consistently outperform it. Bold marks the higher score within each pair.}
  \label{tab:unsuccessful_ideas}
  \footnotesize
  \setlength{\tabcolsep}{1.5pt}
  \setlength{\aboverulesep}{0pt}
  \setlength{\belowrulesep}{0pt}
  \renewcommand{\arraystretch}{1.18}
  \begin{tabularx}{\columnwidth}{@{}lc|c|*{4}{>{\centering\arraybackslash}X}@{}}
    \toprule
    \textbf{Method} & \textbf{Sampling} & \textbf{mAP}
      & \textbf{mAP$_{\mathrm{SR}}$} & \textbf{mAP$_{\mathrm{MR}}$}
      & \textbf{mAP$_{\mathrm{LR}}$} & \textbf{mAP$_{\mathrm{UR}}$} \\
    \midrule
    \midrule
    \rowcolor{black!6}
    FoRC & Uniform
      & \textbf{52.04} & \textbf{68.63} & \textbf{61.14}
      & \textbf{44.96} & \textbf{27.88} \\
    SOM & Uniform
      & 50.95 & 66.77 & 59.46 & 44.91 & 26.46 \\
    \midrule
    \rowcolor{black!6}
    FoRC & FOVEA
      & 52.68 & 66.67 & 61.14 & \textbf{47.49} & \textbf{28.38} \\
    RGF & Guided
      & \textbf{52.70} & \textbf{66.85} & \textbf{61.95} & 45.75 & 27.44 \\
    \bottomrule
  \end{tabularx}
  \vspace{-1em}
\end{table}

\section{Dataset Quality}
\label{sec:supp_dataset_quality}

TruckDrive~\cite{Ghilotti_2026_CVPR} and TruckScenes~\cite{fent2024man} are some of the only public datasets that provide sensor data and annotations needed to advance long-range perception in autonomous driving. However, annotating tiny objects located hundreds of meters away from a vehicle is a challenging task, which can result in errors. In both datasets, we repeatedly found labels that disagreed with what was visible in the image. The figures presented in this section show selected examples of those recurring patterns. Such discrepancies can give models inconsistent training targets and make differences in mAP between models or experiments harder to interpret.

\begin{figure}[h]
  \centering
  \includegraphics[width=0.75\columnwidth]{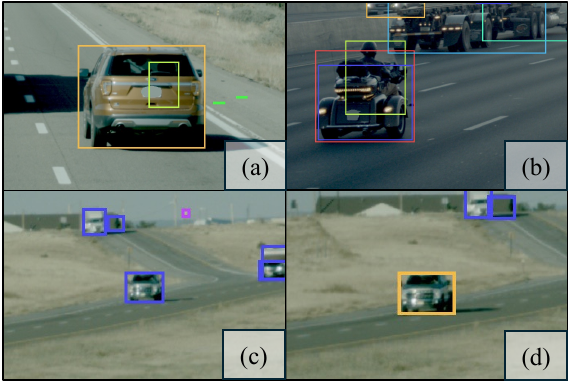}
  \caption{\textbf{Examples of annotation issues in TruckDrive.}
  (a) A \emph{Person} box inside a car.
  (b) Overlapping \emph{Vehicle}, \emph{Bike}, and \emph{Person} boxes.
  (c,d) The same car is labeled \emph{Vehicle} and \emph{Passenger Car}
  in consecutive frames.}
  \label{fig:supp_data_qual_td}
  \vspace{-1em}
\end{figure}

\paragraph{TruckDrive.}
Many TruckDrive annotations mark objects that are partially or fully occluded. We also repeatedly found \emph{Person} boxes inside passenger cars where no person could be seen, as in Fig.~\ref{fig:supp_data_qual_td}(a). In these cases the training labels ask the detector to find an object with little visible evidence. Overlapping annotations also are a common problem across scenes, as in panel (b), where \emph{Person}, \emph{Vehicle}, and \emph{Bike} boxes cover the same foreground object.

We also found inconsistencies between the generic \emph{Vehicle} label and more specific labels. Passenger cars, semitrucks, and bikes all fall under the broad meaning of \emph{Vehicle}, which TruckDrive scores as a separate class. The generic label is used mostly at long range, where those distinctions are difficult to make. In panels (c) and (d), the same car is labeled \emph{Vehicle} in one frame and \emph{Passenger Car} in the next, giving the detector conflicting labels for the same object. During evaluation, this leads to lower metrics, even when the predicted class is technically correct.

\begin{figure}[!ht]
  \centering
  \includegraphics[width=0.75\columnwidth]{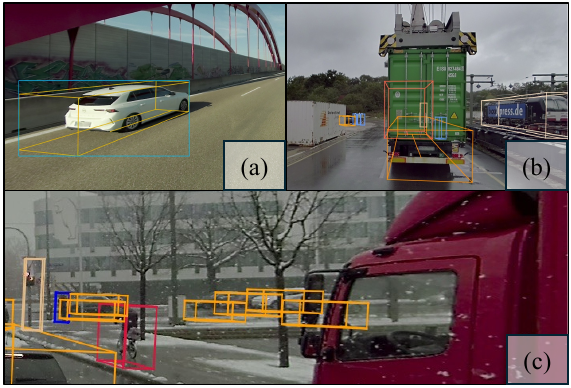}
  \caption{\textbf{Examples of issues with projected boxes in TruckScenes.}
  (a) A loose cuboid produces a box that includes background.
  (b) An unannotated object obstructs the view.
  (c) Boxes are displaced from distant objects.}
  \label{fig:supp_data_qual_ts}
  \vspace{-1em}
\end{figure}

\paragraph{TruckScenes.}
For TruckScenes, we generate 2D bounding box annotations from 3D cuboids, as described in Sec.~\ref{sec:supp_truckscenes}. We found many cuboids that fit loosely around the annotated object. Their projections therefore include substantial background, such as the empty road behind the car in Fig.~\ref{fig:supp_data_qual_ts}(a). We also saw many projected boxes for objects that were partially or fully occluded. The filter in Sec.~\ref{sec:supp_truckscenes} can identify occlusions by other annotated cuboids. However, in cases like panel (b), the obstruction has no annotation of its own, which means that it becomes impossible to remove the occluded label through heuristics alone.

We also repeatedly saw projected boxes shifted away from distant objects, as illustrated in panel (c). Camera miscalibration could explain some of these offsets. If cuboid placement depends on an estimated ground plane, a small error in road slope could produce a vertical placement error that grows with distance. For a distant object only a few pixels wide, a small shift in the reference box can bring an accurate prediction below the IoU threshold.

\section{Additional Qualitative Results}

Fig.~\ref{fig:supp_qualitative} presents additional qualitative examples from TruckDrive~\cite{Ghilotti_2026_CVPR} across different scenes. Similar to Fig.~\ref{fig:qualitative}, FoRC consistently detects more objects in the long and ultra-long ranges. 

\begingroup
\makeatletter
\setlength{\@dblfptop}{0pt}
\makeatother
\begin{figure*}[t]
  \centering
  \includegraphics[width=\textwidth]{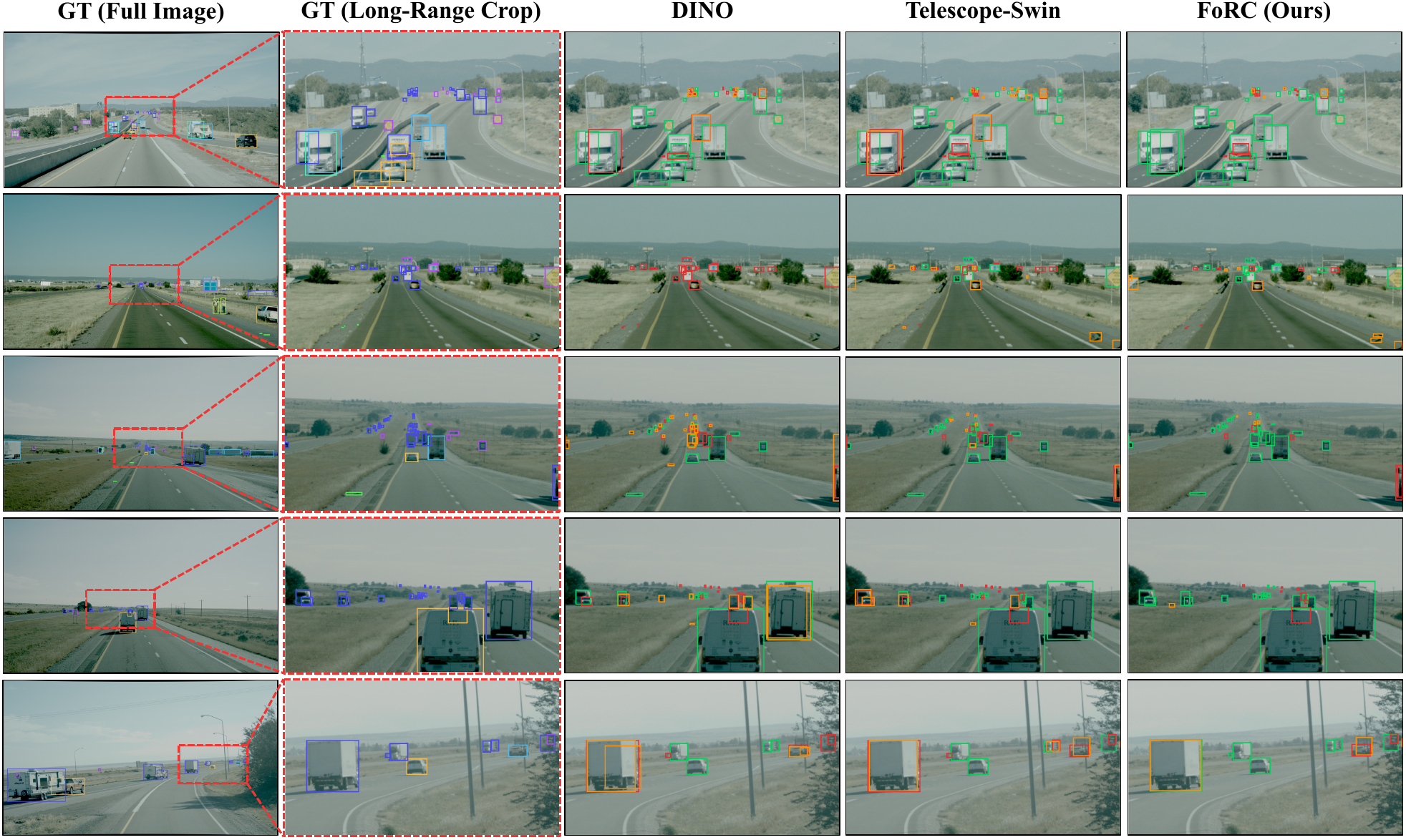}
  \caption{\textbf{Additional qualitative comparison on TruckDrive}~\cite{Ghilotti_2026_CVPR}. Each row shows a sample from a different validation sequence. The first column presents the full image, with a red rectangle marking the region enlarged in the remaining columns. These show the ground-truth annotations followed by detections from DINO~\cite{zhang2022dino}, Telescope-Swin~\cite{ewen2026telescope}, and our model. Ground-truth boxes in the first two columns are colored by object class. In the detection panels, green denotes true positives, red denotes missed ground-truth objects, and orange denotes false positives.}
  \label{fig:supp_qualitative}
  \vspace{-1em}
\end{figure*}
\clearpage
\endgroup

\end{document}